\documentclass[10pt,twocolumn,letterpaper]{article}
\usepackage[accsupp]{axessibility}

\usepackage[pagenumbers]{cvpr} 

\usepackage{stfloats}

\definecolor{cvprblue}{rgb}{0.21,0.49,0.74}
\usepackage[pagebackref,breaklinks,colorlinks,allcolors=cvprblue]{hyperref}

\usepackage{multirow}
\usepackage{subcaption}
\usepackage{booktabs}
\usepackage{pifont}

\usepackage{xcolor}
\definecolor{MethodBlue}{HTML}{0072B2}
\definecolor{MethodOrange}{HTML}{E69F00}
\definecolor{MethodTeal}{HTML}{009E73}

\usepackage{tikz}

\newcommand{\circnum}[1]{%
  \tikz[baseline=(c.base)]\node (c)
    [draw, circle, inner sep=0.25ex, line width=0.4pt]{\scriptsize #1};}

\usepackage[final]{microtype} 
\microtypesetup{
    expansion=true,
    stretch=10,
    shrink=30     
}

\renewcommand{\paragraph}[1]{\vspace{.5em}\noindent\textbf{#1}}

\usepackage[table]{xcolor}
\definecolor{OursRow}{RGB}{222,235,247}
\usepackage{array}
\usepackage{tabularx}
\newcolumntype{G}{>{\color{gray}\arraybackslash}c} 

\usepackage{bbm}

\makeatletter
\let\anyco@includegraphics\includegraphics
\renewcommand{\includegraphics}[2][]{%
  \IfFileExists{#2}%
    {\anyco@includegraphics[#1]{#2}}%
    {\anyco@includegraphics[draft,#1]{#2}}%
}
\makeatother

\def\confName{CVPR}
\def\confYear{2027}

\title{Canonicalization-Free 3D Shape Completion with Generative Priors}

\author{ Zhaiyu Chen$^{1,2,3}$ \quad Dekai Zhu$^1$ \quad Dominik Narnhofer$^{2}$ \quad
Konrad Schindler$^{2}$ \quad Xiao Xiang Zhu$^{1,3}$
\\[0.20cm]
  {
    $^{1}$Technical University of Munich \quad\quad
    $^{2}$ETH Zurich \quad\quad
    $^{3}$Munich Center for Machine Learning
  }
}

\begin{document}
\twocolumn[{
\maketitle
\begin{center}
\vspace{-2.5em}
\includegraphics[width=0.98\textwidth]{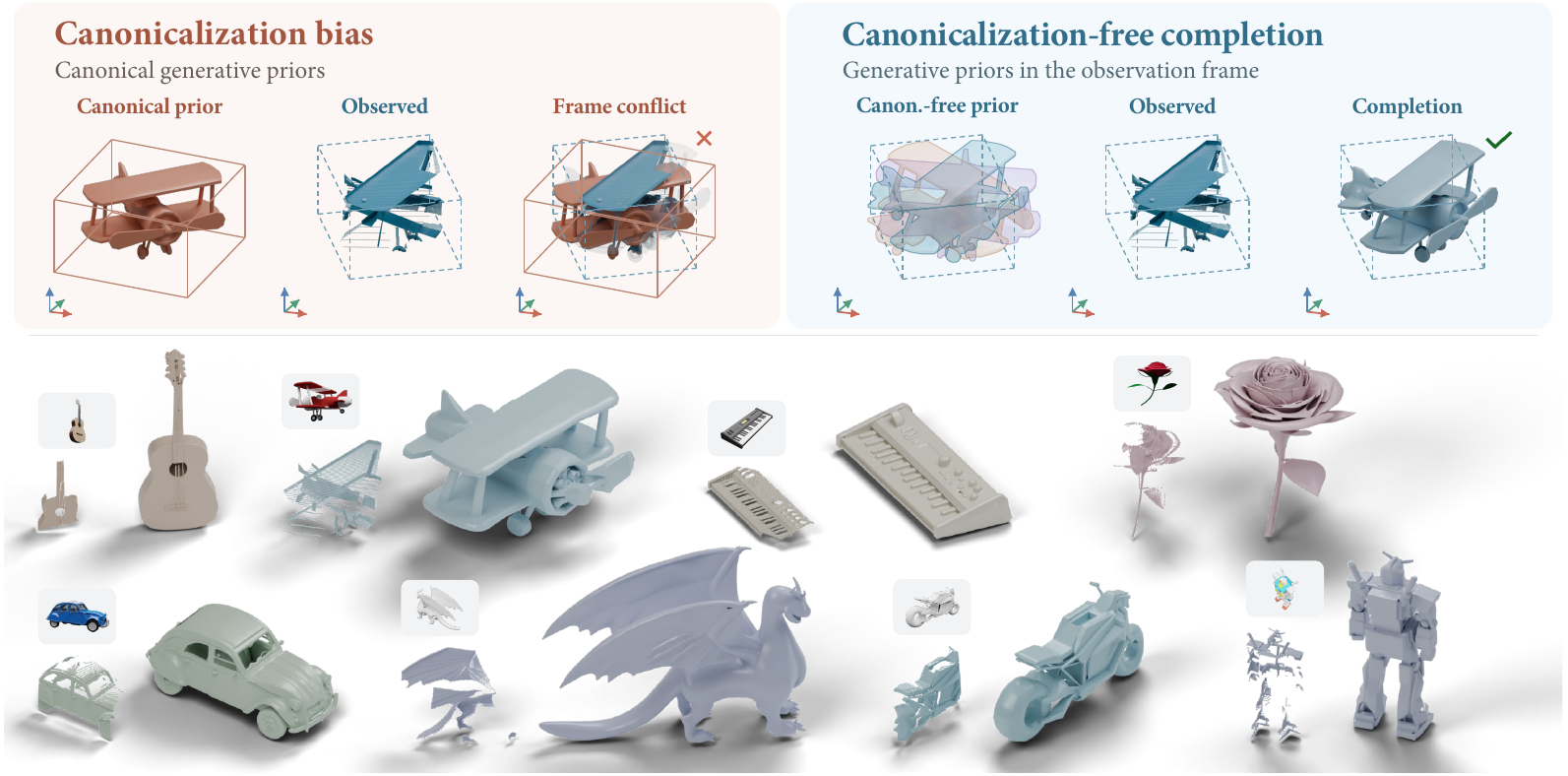}
\end{center}
\vspace{-0.6cm}
\captionsetup{type=figure}
\captionof{figure}{\textbf{Overcoming canonicalization bias in generative shape completion.} Pretrained generative priors assume canonical object placement, which requires knowledge of the object's full shape and extent. Partial observations lack this information, posing a fundamental obstacle to using these priors for shape completion (top left). \textsc{AnyCo} brings these priors into the observation frame without privileged canonicalization (top right). Across diverse objects, it produces plausible completions that remain faithful to observed geometry (bottom).}\label{fig:teaser}
\vspace{0.25em}
}]

\begin{abstract}
Pretrained 3D generative models offer powerful shape priors, but their canonical frames depend on complete geometry that is unavailable from partial observations. We introduce \textnormal{\textsc{AnyCo}}, which repurposes these priors for shape completion by anchoring their spatial representation to the observation rather than assuming canonical placement. Since missing geometry may extend beyond the observed extent, we adopt a foveated parameterization that accommodates unbounded space within the prior's finite grid. We condition the Trellis.2 sparse structure flow on partial geometry, then refine its predictions to reinforce observation fidelity. Evaluations without privileged canonicalization on synthetic point clouds, real scans, and VGGT-estimated geometry demonstrate effective recovery of missing geometry, with and without image guidance. With image guidance on Toys4K, \textnormal{\textsc{AnyCo}} reduces Chamfer distance by $58\%$ relative to the strongest generative baseline. Our work extends pretrained generative priors to more realistic observation settings.
\href{https://anyco-completion.github.io}{Project page}.
\end{abstract}
    
\section{Introduction}
\label{sec:intro}

Real-world 3D observations are often incomplete due to occlusion and limited sensor coverage. Shape completion recovers the unobserved geometry to obtain complete shape representations for, \eg, robotic grasping~\cite{varley2017shape}, autonomous driving~\cite{zheng2024towards}, or digital heritage preservation~\cite{tabib2023defi}. A partial observation admits multiple plausible completions, motivating a generative formulation that couples shape priors with fidelity to the observed geometry.

Pretrained 3D generative models provide rich priors over complete geometry~\cite{nichol2022pointe,jun2023shape,zhao2023michelangelo,zhang2024clay,li2025triposg,trellis,trellis2,hunyuan3d} and can be conditioned on partial inputs for shape completion~\cite{points2three,axolotl3d}. Yet these priors typically learn shape distributions in canonical coordinate frames anchored on the complete geometry. Partial observations cannot reliably determine the pose and scale of these frames. This \emph{canonicalization bias} makes conditioning depend on the placement of the observation rather than its geometry alone. Deriving the frame requires privileged information that is unavailable at inference.

\newpage
\textit{How can pretrained generative priors complete shapes without privileged canonicalization?} We identify three design principles. \circnum{1}~\textit{Observation anchoring.} The partial observation is the only available spatial reference. The frame must therefore be determined from this observation alone, without assumptions about the canonical pose and scale of the unknown complete shape. \circnum{2}~\textit{Adaptive spatial support.} Missing geometry can extend far beyond the observed bounds, whereas the pretrained prior is defined in a finite, bounded space. Uniform expansion would sacrifice local precision yet still cannot guarantee that the complete shape lies within the grid. The representation must therefore span an unknown extent while retaining resolution near observed surfaces and preserving the prior's native grid layout. \circnum{3}~\textit{Evidence preservation.} Plausibility does not imply fidelity to the observations. Observed surfaces constrain the inference of missing geometry and should be preserved in the completed shape.

Following these principles, we introduce \textsc{AnyCo}, an approach that adapts pretrained 3D generative priors for shape completion without privileged canonicalization. Our key idea is to redefine the prior's spatial representation relative to the partial observation, allowing the complete shape to be inferred in the input coordinate frame. A foveated mapping brings unbounded physical space into the prior's finite grid, preserving resolution near observed surfaces while contracting distant regions to accommodate unknown object extent. Changing the spatial reference also changes how complete shapes are represented to the prior. Lightweight adaptation enables the prior to interpret the partial observation in this representation and infer the missing geometry. The same model supports completion with or without image guidance, using the observation as its spatial reference. Images provide complementary shape cues without requiring registration to the point cloud. We then refine the generated structure with the frozen prior in its native spatial metric to mitigate resampling artifacts, while retaining observed occupancy before mesh synthesis. We demonstrate the effectiveness of this formulation with two generative priors, Trellis.2~\cite{trellis2} and Direct3D-S2~\cite{direct3ds2}. In summary, our contributions are:
\begin{itemize}[leftmargin=1.2em]
    \item We develop a general approach to shape completion with pretrained 3D generative priors, reconciling their assumption of a canonical pose and scale with a spatial reference derived from partial observations alone.
    \item We introduce a foveated spatial representation anchored to the observation, mapping unbounded physical space into finite grids to accommodate unknown object extent while retaining fine resolution near observed surfaces.
    \item We demonstrate effective shape completion across synthetic and real scans, achieving $58\%$ lower Chamfer distance on Toys4K and $16\%$ higher hidden surface recall on OmniObject3D. Code will be released.
\end{itemize}

\vspace{.5em}
\section{Related Work}
\label{sec:relatedwork}
\vspace{-0.5em}

\paragraph{3D shape completion.}
Supervised completion methods recover missing geometry through volumetric processing~\cite{dai2017shape,han2017highres,xie2020grnet}, point cloud generation~\cite{yuan2018pcn,wen2020sanet,tchapmi2019topnet,xiang2021snowflakenet,zhou2022seedformer,yu2021pointr,yu2023adapointr,chen2023anchorformer,cai2024odgnet,yan2025symmcompletion}, or parametric primitive prediction~\cite{chen2025paco,chen2026unico}. Occupancy and signed distance fields provide continuous surface representations~\cite{mescheder2019occupancy,park2019deepsdf,peng2020convonet}. Unlike discrete predictions, these fields allow surface geometry to be reconstructed at arbitrary spatial resolutions. Generative methods learn autoregressive shape priors~\cite{yan2022shapeformer,mittal2022autosdf} or apply diffusion to points~\cite{zhou2021pvd}, shape latents~\cite{zeng2022lion,zhang2023shape2vecset,humt2026evaluating}, and distance fields or their latents~\cite{chou2023diffusionsdf,cheng2023sdfusion,chu2023diffcomplete}. A partial observation may admit multiple plausible completions, whereas a deterministic network predicts a single reconstruction. Generative models represent this ambiguity through learned shape distributions, providing a natural basis for conditioning pretrained priors on observed geometry.

\vspace{-0.5em}

\paragraph{Geometry-conditioned generation.}
Pretrained priors support completion through synthesized views~\cite{wei2025pcdreamer,huang2025compc} or depth-based image prompting followed by geometric alignment~\cite{li2025genpc}. Structured 3D priors such as Trellis.2~\cite{trellis,trellis2} and Direct3D-S2~\cite{direct3ds2} provide a basis for conditioning generation directly on geometric evidence. Hunyuan3D-Omni~\cite{hunyuan3d2025omni} accepts spatial controls, and SAM 3D~\cite{sam3d} incorporates scene point maps. ShapeR~\cite{siddiqui2026shaper} combines SLAM points with posed images and text. Other adaptations fuse partial points, images, visibility masks, and cameras~\cite{axolotl3d}, or inpaint sparse structure before boundary refinement~\cite{points2three}. Training-free approaches condition pretrained priors through noising and denoising~\cite{meng2022sdedit,spacecontrol}, sampling guided by observations~\cite{lugmayr2022repaint,chung2023diffusion}, or spatial replacement with latent optimization~\cite{lascomp}. We adapt such structured priors to partial geometry that is either observed directly or estimated by feedforward models~\cite{vggt,vggtomega,depthanythingv3}, but without privileged canonicalization.

\vspace{-0.5em}

\paragraph{Canonicalization bias.}
Using complete geometry to canonicalize partial observations can leak privileged pose and scale cues, encouraging memorization of absolute positions rather than reasoning from partial geometry~\cite{simeco}. This dependence on ground truth geometry can persist even in training-free completion~\cite{lascomp}. Learned approaches estimate canonical frames from partial shapes~\cite{sajnani2022condor}, couple canonicalization with completion~\cite{sen2023scarp,xu2024pclc}, or finetune generators for consistent orientations across categories~\cite{lu2025orientation}. Equivariant completion enforces consistency under $\mathrm{SO(3)}$~\cite{wu2022equivpcn}, $\mathrm{SE(3)}$~\cite{bekci2025escape}, or $\mathrm{SIM(3)}$ transforms~\cite{simeco}. While these approaches address coordinate variation, they rely on dedicated equivariant architectures rather than reusing pretrained generative priors. \textsc{AnyCo} instead adapts the spatial parameterization to the observation, retaining the prior's native grid without privileged alignment or redesigning the generative backbone.

\vspace{0.5em}
\begin{figure*}[ht]
  \centering
  \includegraphics[width=0.99\linewidth]{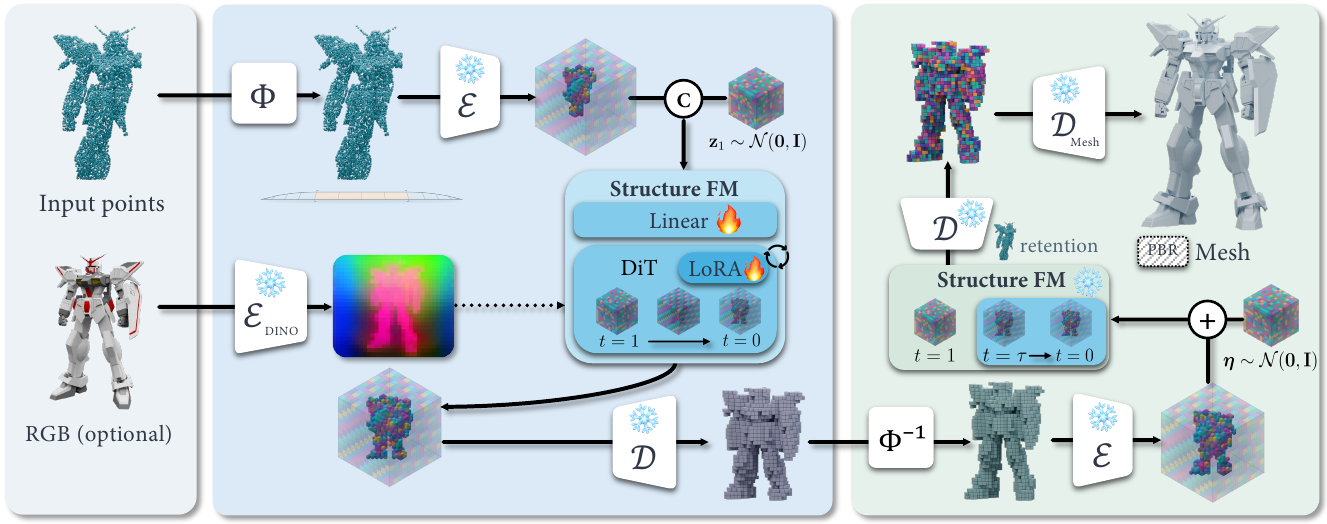}
  \caption{\textbf{Architecture of \textsc{AnyCo}.} Input points are mapped to the foveated grid through $\Phi$ and encoded into a sparse structure latent. This latent is concatenated with the noisy latent to condition a LoRA-adapted Trellis.2 structure flow model, with optional image guidance. The generated latent is decoded, mapped to input coordinates through $\Phi^{-1}$, and transferred to the native uniform grid for stochastic refinement with the frozen flow while retaining observation before mesh synthesis. The entire process requires no privileged canonicalization.}
  \label{fig:architecture}
\vspace{-1em}
\end{figure*}

\section{Method}
\label{sec:method}

\subsection{Problem Formulation}

Given a partial point cloud $\mathcal{P}\subset\mathbb{R}^{3}$, we seek a complete surface $\widehat{\mathcal{S}}$ that recovers plausible missing geometry while remaining faithful to the observed surfaces in the input coordinate frame. An optional unposed image $\mathcal{I}$ of the same object provides complementary shape cues. In contrast to prevailing practices that canonicalize partial inputs using complete ground truth geometry~\cite{yu2023adapointr,lascomp,hunyuan3d2025omni}, our canonicalization-free formulation anchors the spatial reference to the partial observation alone, with the complete surface $\mathcal{S}$ serving only as a training target. Since missing geometry may extend beyond the observed bounds, we adopt a foveated spatial parameterization defined by $\mathcal{P}$ to accommodate unknown shape extent within the finite grid of a pretrained generative prior. We adapt this prior for conditional shape completion, then refine the generated structure using the frozen structure flow while retaining observed support. Our implementation supports Trellis.2~\cite{trellis2} and Direct3D-S2~\cite{direct3ds2}, while the formulation extends in principle to other priors with compatible spatial representations. Fig.~\ref{fig:architecture} illustrates our framework.

\subsection{Foveated Spatial Parameterization}
To reuse a pretrained generative prior, we preserve its native grid layout and instead redefine how physical space maps into it. We first normalize coordinates using only the partial observation. Let $\mathbf{c}_{\mathcal{P}}$ be the center of the axis-aligned bounds of $\mathcal{P}$ and $\ell_{\mathcal{P}}>0$ their longest side length. We define $\mathcal{N}_{\mathcal{P}}(\mathbf{x})=(\mathbf{x}-\mathbf{c}_{\mathcal{P}})/\ell_{\mathcal{P}}$, removing translation and scale.

\begin{figure}[t]
  \centering
  \includegraphics[width=\linewidth]{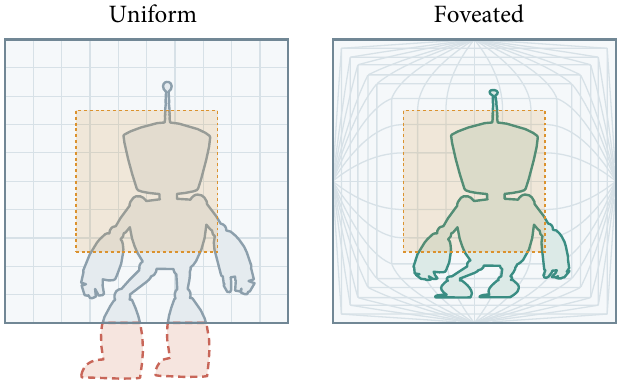}
  \vspace{-0.3em}
  \caption{\textbf{Uniform \vs foveated spatial parameterization.} A uniform grid can truncate missing geometry beyond its fixed extent (left). Our foveated mapping preserves resolution near the observation while compressing distant space, accommodating the unknown extent of the complete shape within the same finite grid (right).}
  \label{fig:frame}
\vspace{-0.5em}
\end{figure}

As illustrated in Fig.~\ref{fig:frame}, a uniform mapping to a finite grid would require fixing the physical extent in advance, potentially truncating missing geometry. Inspired by spatial contraction in neural radiance fields~\cite{barron2022mipnerf360}, we instead map all of $\mathbb{R}^3$ into the bounded chart $(-1,1)^3$. For $\bar{\mathbf{x}}=\mathcal{N}_{\mathcal{P}}(\mathbf{x})$ and $r=\|\bar{\mathbf{x}}\|_{\infty}>0$, we define
\begin{equation}
\Phi_{\mathcal{P}}(\mathbf{x})=\frac{\rho(r)}{r}\bar{\mathbf{x}},\qquad
\rho(r)=
\begin{cases}
\dfrac{r}{2c}, & r\leq c,\\[2pt]
1-\dfrac{c}{2r}, & r>c,
\end{cases}
\label{eq:foveated_mapping}
\end{equation}
with $\Phi_{\mathcal{P}}(\mathbf{c}_{\mathcal{P}})=\mathbf{0}$. The parameter $c>0$ defines a uniformly scaled central region, which contains all observed points when $c\geq1/2$. Beyond this region, outer grid cells cover increasingly large physical regions. The $\ell_{\infty}$ radius keeps the contraction's level sets cubic and aligned with the grid.

The mapping is bijective, so geometry generated in the chart can be returned directly to the input frame through $\Phi_{\mathcal{P}}^{-1}$. During training, we map the complete target $\mathcal{S}$ with the same $\Phi_{\mathcal{P}}$ used for its partial observation. The encoded partial and complete geometries thus share a spatial reference, allowing the flow to learn missing structure relative to the observation.

\subsection{Generative Completion}

\paragraph{Geometric conditioning.}
To condition the prior on observed geometry, we encode the partial observation and complete targets in the shared chart. We use the frozen sparse structure encoder and decoder of Trellis.2. Let $\mathcal{V}$ denote occupancy voxelization and $\mathcal{E}$ the encoder's posterior mean. Encoding the mapped observation and complete target gives
\begin{equation}
\mathbf{e}_{\mathcal{P}}=\mathcal{E}(\mathcal{V}(\Phi_{\mathcal{P}}(\mathcal{P}))),\qquad
\mathbf{z}_0=\mathcal{E}(\mathcal{V}(\Phi_{\mathcal{P}}(\mathcal{S}))).
\label{eq:partial_latent}
\end{equation}
The partial encoding $\mathbf{e}_{\mathcal{P}}$ remains fixed throughout generation. We concatenate it with the noisy latent $\mathbf{z}_t$ along channels and extend the pretrained input projection with zero-initialized weights for the additional channels. Because foveation changes the representation of complete shapes, we also adapt the flow with LoRA~\cite{hu2022lora}. We train only these additional projection weights and the LoRA parameters, keeping all pretrained parameters frozen. The LoRA output projections are also initialized to zero, so the adapted flow matches the pretrained model at initialization. Optional image features $\mathbf{d}$ from the frozen image encoder~\cite{simeoni2025dinov3} enter through the existing cross-attention path. During training, we randomly drop image conditioning while retaining the partial encoding, enabling shape completion with or without image guidance.

\paragraph{Conditional generation.}
We learn a distribution of complete structures conditioned on partial geometry using conditional flow matching~\cite{lipman2023flowmatching,liu2023rectifiedflow}. Following the pretrained prior, time runs from noise at $t=1$ toward the clean data endpoint at $t=0$. Let $\boldsymbol{\epsilon}\sim\mathcal{N}(\mathbf{0},\mathbf{I})$. For the clean target $\mathbf{z}_0$, the interpolated latent and target velocity are
\begin{equation}
\begin{aligned}
\mathbf{z}_t&=(1-t)\mathbf{z}_0+t\boldsymbol{\epsilon},\\
\mathbf{v}^*&=\partial_t \mathbf{z}_t=\boldsymbol{\epsilon}-\mathbf{z}_0.
\end{aligned}
\label{eq:flow_path}
\end{equation}
The adapted flow predicts this velocity from the noisy latent, fixed partial encoding, and optional image features. We optimize the trainable parameters $\theta$ by minimizing
\begin{equation}
\mathcal{L}_{\mathrm{FM}}=
\mathbb{E}\!\left[
\|\mathbf{v}_{\theta}(\mathbf{z}_t,\mathbf{e}_{\mathcal{P}},t,\mathbf{d})-\mathbf{v}^*\|_2^2\right].
\label{eq:flow_loss}
\end{equation}
The loss supervises the entire latent grid, including missing regions. The expectation covers training pairs, sampled times, Gaussian noise, and image conditioning dropout. At inference, we integrate the flow from Gaussian noise at $t=1$ toward $t=0$, keeping the conditions fixed. The decoder produces a coarse complete structure on the foveated grid.

\paragraph{Stochastic refinement.}
The foveated spatial parameterization assigns larger physical regions to grid cells farther from the observation, limiting the detail generated there. Transferring this coarse structure to the native uniform grid can also introduce aliasing. We therefore refine the completion with the frozen structure flow before mesh synthesis. We first map occupied voxel centers through $\Phi_{\mathcal{P}}^{-1}$ to obtain a coarse structure $\mathcal{X}$ in the input frame. Its estimated extent allows us to define an invertible normalization $\mathcal{T}$ from the joint bounds of $\mathcal{X}$ and $\mathcal{P}$ into the native cube $(-1/2,1/2)^3$. We resample decoded logits from the foveated grid by trilinear interpolation at $\Phi_{\mathcal{P}}(\mathcal{T}^{-1}(\mathbf{y}))$, where $\mathbf{y}$ denotes native grid coordinates, then encode the resampled occupancy as $\mathbf{u}_0$, the clean latent used to initialize refinement. This places the generated structure in the spatial parameterization used by the pretrained prior.
Following SDEdit-style refinement~\cite{meng2022sdedit,spacecontrol}, we restart the frozen flow at an intermediate noise level,
\begin{equation}
\mathbf{u}_{\tau}=(1-\tau)\mathbf{u}_0+\tau\boldsymbol{\eta},
\qquad \boldsymbol{\eta}\sim\mathcal{N}(\mathbf{0},\mathbf{I}),
\label{eq:native_refinement}
\end{equation}
with $\tau\in(0,1)$. Integrating toward zero with condition $\mathbf{d}$ lets the frozen prior regularize the transferred structure. The coarse prediction provides both the extent and the initial geometry for refinement without using ground truth bounds.

\paragraph{Observation retention.}
Conditioning guides completion but does not ensure that generation and refinement retain observed support. We therefore enforce observed occupancy directly during refinement. Let $\mathbf{O}_{\mathcal{P}}=\mathcal{V}_{\mathrm{nat}}(\mathcal{T}(\mathcal{P}))$ denote the partial observation voxelized on the native grid. We apply this constraint during late refinement, allowing the frozen prior to first regularize the transferred structure. Given the current refinement latent $\mathbf{u}_t$, we estimate the clean latent using the frozen flow $\mathbf{v}_{\mathrm{base}}$ following Eq.~\ref{eq:flow_path}:
\begin{equation}
    \widehat{\mathbf{u}}_0
    =\mathbf{u}_t-t\,\mathbf{v}_{\mathrm{base}}(\mathbf{u}_t,t,\mathbf{d}).
    \label{eq:clean_prediction}
\end{equation}
The decoder $\mathcal{D}$ produces occupancy logits from this estimate. We retain observed occupancy by voxelwise union, allowing the prior to revise unobserved regions. Re-encoding gives the corrected clean latent $\widetilde{\mathbf{u}}_0$, which we use to update the current state to $\widetilde{\mathbf{u}}_t$:
\begin{equation}
\begin{aligned}
\widetilde{\mathbf{u}}_0&=\mathcal{E}\!\left(
\mathbbm{1}[\mathcal{D}(\widehat{\mathbf{u}}_0)>0]\lor \mathbf{O}_{\mathcal{P}}\right),\\
\widetilde{\mathbf{u}}_t&=\mathbf{u}_t+(1-t)(\widetilde{\mathbf{u}}_0-\widehat{\mathbf{u}}_0).
\end{aligned}
\label{eq:corrected_state}
\end{equation}
Here $\mathbbm{1}[\cdot]$ is a voxelwise indicator and $\lor$ denotes voxelwise union. The factor $1-t$ transfers the clean correction to the current state while preserving its implied noise component. We re-evaluate the frozen velocity at the corrected state before continuing integration. After refinement, a final occupancy union restores any observed cells lost during encoding and decoding. The frozen shape flow and decoder synthesize a mesh on this support, and $\mathcal{T}^{-1}$ returns it to the input frame.

\begin{table*}[!t]
\centering
\caption{\textbf{Generative completion on \textit{Toys4K}.} All methods use the same objects and views. $\dagger$: inference uses known camera extrinsics, including for coordinate restoration. $\ddagger$: image-only reference evaluated in a predefined canonicalized object frame, with metrics in gray. Training distinguishes learned generators (\ding{51}), lightweight adaptation (\ding{51}$^{*}$), and test-time optimization (\ding{55}), all using pretrained models. F-Score uses threshold $0.05$. PSNR-N is in dB, and other metrics are multiplied by $100$. Best results are \textbf{bold} and second best \underline{underlined}.}
\label{tab:multimodal_completion}
\label{tab:zero_shot}
\footnotesize
\renewcommand{\arraystretch}{1.08}
\setlength{\tabcolsep}{3.5pt}
\begin{tabular}{lccc*{8}{c}}
\toprule
\multirow{2}{*}{Method}
& \multirow{2}{*}{Training}
& \multicolumn{2}{c}{Input}
& \multicolumn{4}{c}{Overall Geometry}
& \multicolumn{2}{c}{Observation Fidelity}
& \multicolumn{2}{c}{Surface Quality} \\
\cmidrule(lr){3-4}\cmidrule(lr){5-8}\cmidrule(lr){9-10}\cmidrule(lr){11-12}
& & RGB & Partial & CD $\downarrow$ & F-Score $\uparrow$ & Comp. $\downarrow$ & H-Rec. $\uparrow$ & CD $\downarrow$ & F-Score $\uparrow$ & PSNR-N $\uparrow$ & LPIPS-N $\downarrow$ \\
\midrule

Trellis.2$^{\ddagger}$~\cite{trellis2}
& \ding{51}
& \textcolor{MethodBlue}{$\bullet$} & \textcolor{gray}{--}
& \textcolor{gray}{8.53} & \textcolor{gray}{77.18} & \textcolor{gray}{4.45} & \textcolor{gray}{74.68} & \textcolor{gray}{8.78} & \textcolor{gray}{82.99} & \textcolor{gray}{16.4120} & \textcolor{gray}{24.24} \\  

SAM 3D$^{\dagger}$~\cite{sam3d}
& \ding{51}
& \textcolor{MethodBlue}{$\bullet$} & \textcolor{gray}{--}
& 46.67 & 16.68 & 17.77 & 30.67 & 117.35 & 33.86 & 15.6166 & 38.18 \\

SAM 3D$^{\dagger}$~\cite{sam3d}
& \ding{51}
& \textcolor{MethodBlue}{$\bullet$} & \textcolor{MethodOrange}{$\bullet$}
& 14.55 & 46.71 & 5.64 & 59.14 & 18.89 & 69.07 & 16.3943 & 34.37 \\  

Hy3D-Omni$^{\dagger}$~\cite{hunyuan3d2025omni}
& \ding{51}
& \textcolor{MethodBlue}{$\bullet$} & \textcolor{gray}{--}
& 47.32 & 13.51 & 16.06 & 26.67 & 72.13 & 39.62 & 13.9835 & 51.01 \\

Hy3D-Omni~\cite{hunyuan3d2025omni}
& \ding{51}
& \textcolor{MethodBlue}{$\bullet$} & \textcolor{MethodOrange}{$\bullet$}
& 11.78 & 62.92 & 6.08 & 35.40 & 3.49 & 94.28 & 18.4901 & 25.91 \\

ShapeR$^{\dagger}$~\cite{siddiqui2026shaper}
& \ding{51}
& \textcolor{MethodBlue}{$\bullet$} & \textcolor{MethodOrange}{$\bullet$}
& 6.92 & 80.26 & 4.14 & 61.11 & 2.16 & 98.76 & 19.0412 & 24.29 \\

LaS-Comp~\cite{lascomp}
& \ding{55}
& \textcolor{gray}{--} & \textcolor{MethodOrange}{$\bullet$}
& 9.06 & 77.82 & 6.23 & 49.12 & 3.54 & 98.95 & 20.5822 & \underline{18.94} \\

\midrule

\rowcolor{OursRow}
\textsc{AnyCo} (ours)
& \ding{51}$^{*}$
& \textcolor{gray}{--} & \textcolor{MethodOrange}{$\bullet$}
& \underline{5.78} & \underline{86.02} & \underline{2.46} & \underline{78.00} & \underline{1.79} & \underline{99.94} & \underline{20.9975} & 19.70 \\

\rowcolor{OursRow}
\textsc{AnyCo} (ours)
& \ding{51}$^{*}$
& \textcolor{MethodBlue}{$\bullet$} & \textcolor{MethodOrange}{$\bullet$}
& \textbf{2.90} & \textbf{95.52} & \textbf{1.30} & \textbf{92.73} & \textbf{1.61} & \textbf{99.98} & \textbf{22.8183} & \textbf{13.79} \\   

\bottomrule
\end{tabular}
\end{table*}

\section{Experiments}
\label{sec:experiments}

\begingroup
\flushbottom
\clubpenalties 2 10000 0
\widowpenalties 2 10000 0
\setlength{\floatsep}{8pt plus 1pt minus 1pt}
\setlength{\textfloatsep}{12pt plus 1pt minus 1pt}
\setlength{\dbltextfloatsep}{12pt plus 1pt minus 1pt}

\subsection{Setup and Protocol}

\paragraph{Datasets.}
We adapt the pretrained prior using about 20,000 assets, less than $3\%$ of Trellis.2's pretraining set size~\cite{trellis2}. These assets come from the ABO~\cite{collins2022abo}, HSSD~\cite{khanna2024hssd}, and 3D-FUTURE~\cite{fu2021future} subsets of TRELLIS-500K~\cite{trellis}. Rendering 24 views per object yields about 495,000 paired images and depth maps. Depth backprojection provides partial point clouds, while the original meshes supervise completion. We evaluate on synthetic objects from Toys4K~\cite{stojanov2021toys4k} and real scans from OmniObject3D~\cite{wu2023omniobject3d}, using the released depth maps for the latter. Additional evaluations use \mbox{VGGT-$\Omega$}~\cite{vggtomega} point clouds estimated on Toys4K and partial observations from a ScanNet++~\cite{yeshwanth2023scannetpp} scene. We assume an input coordinate frame aligned with gravity, a common convention for real scans~\cite{zhang2026utonia}. Partial observations and complete targets share a random yaw during training and evaluation.

\paragraph{Baselines.}
We compare with SAM 3D~\cite{sam3d}, Hy3D-Omni~\cite{hunyuan3d2025omni}, and ShapeR~\cite{siddiqui2026shaper}, which incorporate partial geometry into generation. LaS-Comp~\cite{lascomp} additionally serves as a test-time optimization baseline. We evaluate each baseline with its supported input modalities and \textsc{AnyCo} with and without image guidance. We provide known camera extrinsics when required to align images with partial geometry or return predictions to the input frame (marked $\dagger$). On Toys4K, evaluation in this frame assesses both shape recovery and placement relative to the observation. For reference, we evaluate Trellis.2~\cite{trellis2} from an image alone in its predefined canonicalized object frame.

\paragraph{Metrics.}
We uniformly sample 50,000 points from each mesh. Chamfer distance (CD)~\cite{fan2017psgn} sums mean nearest neighbor distances in both directions, \mbox{F-Score}~\cite{tatarchenko2019reconstruction} measures agreement at threshold $0.05$, and completeness error (Comp.) averages distances from reference samples to the prediction. Unless otherwise noted, these metrics measure overall geometry. Observation fidelity uses CD and F-Score in the visible region, defined by samples within $0.05$ of the partial point cloud. Hidden surface recall (H-Rec.) is the fraction of remaining reference samples within $0.05$ of the prediction. \mbox{PSNR-N} and \mbox{LPIPS-N}~\cite{zhang2018lpips} assess normal maps rendered at shared viewpoints. To compare errors across object sizes on OmniObject3D, we report distances in units of the reference bounding box's longest side. The same scale is applied to predictions, references, and partial observations only for scoring after completion. To account for scale ambiguity in \mbox{VGGT-$\Omega$} predictions, we register the estimated point clouds to the ground truth before completion. Main table metrics are multiplied by $100$ except PSNR-N (dB). Further implementation details are in the \underline{Appendix}.

\begin{figure*}[!t]
  \centering
  \includegraphics[width=0.98\linewidth]{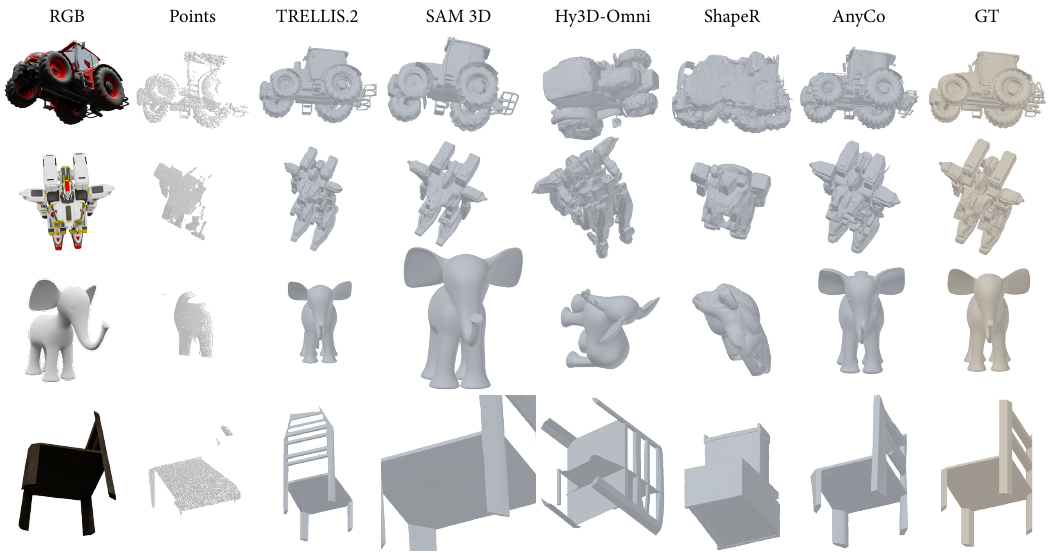}
  \vspace{-0.3em}
  \caption{\textbf{Qualitative comparison on \textit{Toys4K}.} Competing methods often distort global structure or deviate from observed geometry. \textsc{AnyCo} instead produces coherent completions in the input frame, recovering missing geometry while remaining faithful to the partial observation.}
  \label{fig:toys4k}
\end{figure*}

\subsection{Performance and Generalization}

\paragraph{Completion quality.}
Tab.~\ref{tab:multimodal_completion} shows that, from partial geometry alone,  \textsc{AnyCo} achieves lower CD and higher hidden surface recall than every generative baseline with partial input, with $61\%$ lower completeness error than LaS-Comp and no optimization at inference. Adding optional image guidance to the same model nearly halves CD, improves hidden surface recall by $14.7$ percentage points, and reduces \mbox{LPIPS-N} by $30\%$. This yields the best scores across all eight metrics, including $58\%$ lower CD than ShapeR. Visible F-Score remains above $99.9\%$ in both settings, so image guidance improves completion while maintaining observation fidelity. LaS-Comp and Hy3D-Omni also achieve high visible F-Score but recover much less of the hidden surface, showing that fitting observed geometry alone is insufficient. Fig.~\ref{fig:teaser} demonstrates that \textsc{AnyCo} completes diverse object structures. Fig.~\ref{fig:toys4k} shows that baselines often distort object structure or deviate from the observed geometry, consistent with canonicalization bias. \mbox{In contrast,} \textsc{AnyCo} produces coherent completions with high observation fidelity.

\paragraph{Image-derived geometry.}
Geometry estimated from images provides an alternative when 3D observations are unavailable, but completion must then handle reconstruction errors as well as missing surfaces. Tab.~\ref{tab:vggt_completion} compares all methods using the same \mbox{VGGT-$\Omega$}~\cite{vggtomega} point clouds on Toys4K. \textsc{AnyCo} leads all five metrics, with $45\%$ lower CD and $38\%$ higher hidden surface recall than ShapeR. Surface accuracy and hidden coverage improve together, indicating recovery beyond matching the estimated input. Lower LPIPS-N also indicates better perceptual agreement with the reference normal maps. Fig.~\ref{fig:vggt} shows coherent object structure recovered from incomplete point clouds, including vehicle chassis and piano supports.

\begin{table}[t]
\centering
\caption{\textbf{Completion from image-derived geometry on \textit{Toys4K}.} All methods use images and \mbox{VGGT-$\Omega$}~\cite{vggtomega} point clouds registered to ground truth for depth scale. Predictions receive no further alignment. Ground truth partial observations define hidden regions.}
\label{tab:vggt_completion}
\footnotesize
\renewcommand{\arraystretch}{1.08}
\setlength{\tabcolsep}{3pt}
\begin{tabular}{lccccc}
\toprule
Method & CD $\downarrow$ & F-Score $\uparrow$ & Comp. $\downarrow$ & H-Rec. $\uparrow$ & LPIPS-N $\downarrow$ \\
\midrule
ShapeR$^{\dagger}$~\cite{siddiqui2026shaper}
& \underline{8.40} & \underline{75.71} & \underline{4.85} & \underline{62.00} & \underline{20.34} \\
Hy3D-Omni~\cite{hunyuan3d2025omni}
& 11.46 & 66.28 & 6.79 & 45.23 & 22.77 \\
SAM 3D$^{\dagger}$~\cite{sam3d}
& 14.30 & 47.17 & 5.66 & 58.61 & 30.21 \\
\midrule
\rowcolor{OursRow}
\textsc{AnyCo} (ours)
& \textbf{4.62} & \textbf{89.88} & \textbf{2.09} & \textbf{85.46} & \textbf{16.45} \\
\bottomrule
\end{tabular}
\end{table}

\begin{figure}[t]
  \centering
  \includegraphics[width=0.99\linewidth]{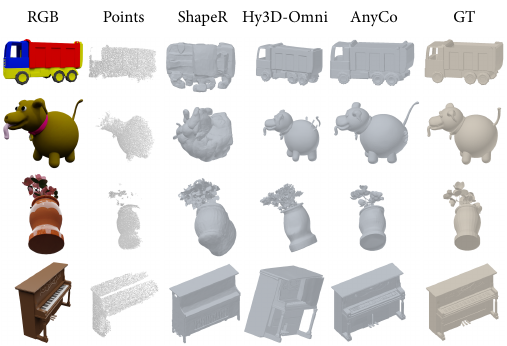}
  \vspace{-0.3em}
  \caption{\textbf{Image-derived geometry.} \textsc{AnyCo} completes point clouds estimated by \mbox{VGGT-$\Omega$}~\cite{vggtomega}, recovering plausible missing geometry despite inaccuracies in the estimated points.}
  \label{fig:vggt}
\end{figure}

\paragraph{Real-scan generalization.}
We evaluate generalization from rendered observations to real scans of objects and scenes. We apply the adapted prior to OmniObject3D without further training. \textsc{AnyCo} leads all five metrics in Tab.~\ref{tab:omniobject3d}, with $29\%$ lower CD and $16\%$ higher hidden surface recall than ShapeR. The LPIPS-N scores are similar, with larger gains in geometric accuracy and recovery of hidden surfaces. Fig.~\ref{fig:omniobject3d} gives a concrete example: baselines omit characteristic parts such as the teapot's spout, while \textsc{AnyCo} recovers these parts and preserves the shape and placement of the observed surfaces. Completing objects from a scene must also preserve their placement relative to one another. We segment objects from a ScanNet++ scan and complete each independently, using its partial observation as the spatial reference. Fig.~\ref{fig:scannetpp} shows that the completed objects retain their positions and orientations in the original scan without any subsequent registration.

\begin{figure}[b]
  \centering
  \includegraphics[width=0.99\linewidth]{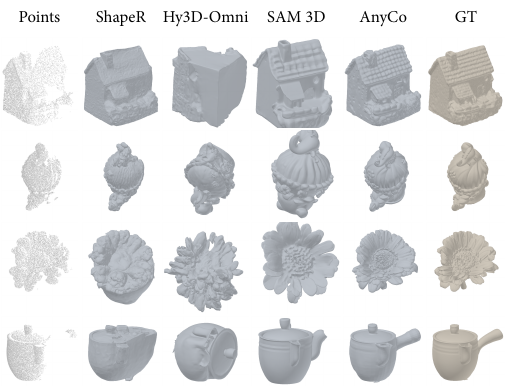}
  \vspace{-0.3em}
  \caption{\textbf{Qualitative comparison on \textit{OmniObject3D}.} Baselines simplify surface detail or distort overall shape. \textsc{AnyCo} recovers missing geometry with coherent structure and finer surface detail.}
  \label{fig:omniobject3d}
\end{figure}

\begin{table}[t]
\centering
\caption{\textbf{Generative completion on \textit{OmniObject3D}.} \textsc{AnyCo} transfers from rendered observations to real scans without further training and leads in geometric accuracy and hidden surface recall.}
\label{tab:omniobject3d}
\footnotesize
\renewcommand{\arraystretch}{1.08}
\setlength{\tabcolsep}{3pt}
\begin{tabular}{lccccc}
\toprule
Method & CD $\downarrow$ & F-Score $\uparrow$ & Comp. $\downarrow$ & H-Rec. $\uparrow$ & LPIPS-N $\downarrow$ \\
\midrule
ShapeR$^{\dagger}$~\cite{siddiqui2026shaper}
& \underline{4.81} & \underline{87.02} & \underline{2.36} & \underline{77.08} & \underline{17.45} \\  

Hy3D-Omni~\cite{hunyuan3d2025omni}
& 9.17 & 70.17 & 4.23 & 46.29 & 25.42 \\  

SAM 3D$^{\dagger}$~\cite{sam3d}
& 15.86 & 40.68 & 6.79 & 52.53 & 36.81 \\  

\midrule
\rowcolor{OursRow}
\textsc{AnyCo} (ours)
& \textbf{3.42} & \textbf{93.92} & \textbf{1.50} & \textbf{89.79} & \textbf{17.40} \\  

\bottomrule
\end{tabular}
\end{table}

\begin{figure}[t]
  \centering
  \includegraphics[width=0.99\linewidth]{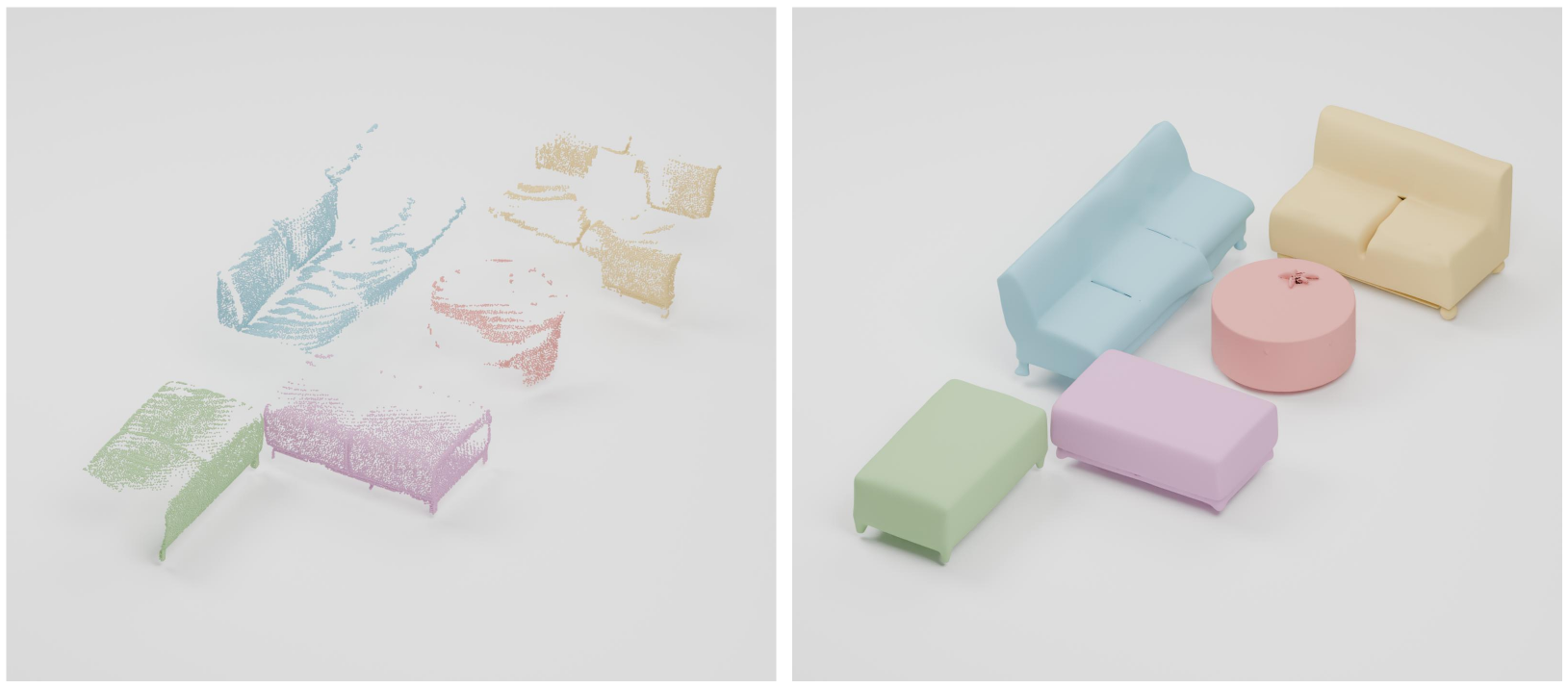}
  \vspace{-0.3em}
  \caption{\textbf{Completion in a \textit{ScanNet++} scene.} Segmented objects (left) are completed independently (right). Colors identify corresponding objects, whose original pose and scale are preserved.}
  \label{fig:scannetpp}
\end{figure}

\subsection{Ablations and Analysis}

\begin{table}[t]
\centering
\caption{\textbf{Design comparisons on \textit{Toys4K}.} All use images and partial geometry: \protect\circnum{1}~without LoRA, \protect\circnum{2}~hard latent inpainting, \protect\circnum{3}~foveated $\ell_2$ mapping, and \protect\circnum{4}~nearest neighbor reprojection after binarization.}
\label{tab:ablation}
\footnotesize
\renewcommand{\arraystretch}{1.08}
\setlength{\tabcolsep}{3pt}
\begin{tabular}{cccccc}
\toprule
Variant & CD $\downarrow$ & F-Score $\uparrow$ & Comp. $\downarrow$ & H-Rec. $\uparrow$ & LPIPS-N $\downarrow$ \\
\midrule
\protect\circnum{1} & 741.24 & 14.45 & 18.11 & 24.87 & 38.01 \\
\protect\circnum{2} & 3.31 & 94.12 & 1.65 & 86.30 & \underline{14.98} \\
\protect\circnum{3} & 3.14 & 94.99 & \textbf{1.28} & \textbf{93.31} & 15.20 \\
\protect\circnum{4} & \underline{3.00} & \underline{95.48} & 1.32 & \underline{93.00} & 15.06 \\
\midrule
\rowcolor{OursRow}
\textsc{AnyCo} (ours) & \textbf{2.90} & \textbf{95.52} & \underline{1.30} & 92.73 & \textbf{13.79} \\
\bottomrule
\end{tabular}
\end{table}

\paragraph{Spatial parameterization.}
The foveated mapping accommodates missing geometry beyond the observed bounds. For the same partial observation, Fig.~\ref{fig:linear_foveated} shows recovery of the dinosaur's tail, which the uniform spatial parameterization truncates. Tab.~\ref{tab:ablation} compares $\ell_2$ and $\ell_\infty$ contractions, which cover unbounded physical space but distribute grid resolution differently. The $\ell_2$ mapping slightly lowers completeness error and increases hidden surface recall, but gives $8\%$ higher CD, lower F-Score, and higher LPIPS-N. This gain in coverage comes at the cost of surface accuracy. We use $\ell_\infty$ for its surface accuracy and cubic level sets aligned with the grid.

\begin{figure}[t]
  \centering
  \includegraphics[width=\linewidth]{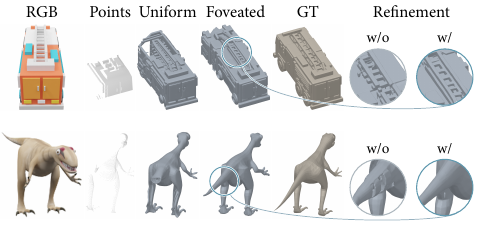}
  \vspace{-0.3em}
  \caption{\textbf{Spatial parameterization and refinement.} The foveated mapping recovers geometry beyond observed bounds (left). Refinement improves local detail on the native uniform grid (right).}
  \label{fig:linear_foveated}
\end{figure}

\paragraph{Flow adaptation.}
Tab.~\ref{tab:ablation} shows that LoRA adaptation of the structure flow's DiT is essential for the foveated spatial parameterization. Training only the additional input projection with the pretrained DiT frozen fails to produce meaningful completions, even with the same partial encoding. Hard latent inpainting fixes the partial encoding at active voxels in the latent grid determined by partial occupancy, and supervises only the remaining voxels. The fixed voxels can span observed and unobserved regions, while their features describe an incomplete shape. Fixing these features as values of a complete shape can therefore constrain the recovery of missing geometry. By concatenating the partial and noisy latents and supervising the entire grid, we achieve lower CD and higher hidden surface recall.

\paragraph{Sampling and refinement.}
The coarse completion provides the extent for transfer to the native uniform grid. Tab.~\ref{tab:ablation} compares nearest-neighbor reprojection of binary occupancy with trilinear interpolation of occupancy logits. The former slightly increases hidden surface recall but yields higher CD and $9\%$ higher LPIPS-N. We therefore retain continuous predictions for better surface quality at similar hidden coverage. Stochastic refinement then uses the frozen structure flow to improve local geometry within the estimated extent. Fig.~\ref{fig:linear_foveated} shows sharper detail and smoother surfaces after refinement.

\paragraph{Observation coverage.}
Fig.~\ref{fig:robustness} reports F-Score across different missing ratios arising from variations in objects and viewpoints. High F-Score at moderate missing ratios indicates recovery of substantial missing geometry. For severely incomplete observations, F-Score drops sharply as both the missing geometry and the full object extent become less constrained. The observed bounds also vary with coverage, changing the spatial reference used by the prior. Even when at least 80\% of the ground-truth surface is unobserved, \textsc{AnyCo} with image guidance recovers 73.8\% of the hidden surface on average. The qualitative examples further show coherent completions extending well beyond the observed bounds.

\begin{figure}[t]
  \centering
  \includegraphics[width=0.99\linewidth]{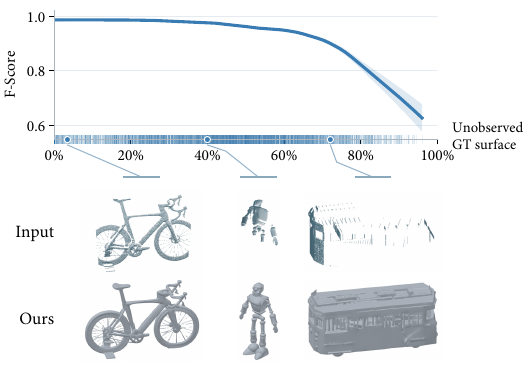}
  \vspace{-0.3em}
  \caption{\textbf{Observation coverage.} F-Score versus missing ratio (top). Examples show completion beyond the observed surfaces at different coverage levels (bottom).}
  \label{fig:robustness}
\end{figure}

\paragraph{Post-hoc alignment.}
Tab.~\ref{tab:input_icp} tests whether alignment to the partial observation narrows the performance gap. We fit similarity transforms with iterative closest point (ICP)~\cite{besl1992registration}, using only predicted surfaces and partial point clouds. ICP reduces SAM 3D's CD by $24\%$ and increases hidden surface recall. For ShapeR and Hy3D-Omni, completeness error falls but CD rises, reflecting greater coverage with less accurate surfaces. \textsc{AnyCo}'s CD changes by less than $1\%$. Even after ICP, the lowest baseline CD remains more than twice that of unaligned \textsc{AnyCo}, while \textsc{AnyCo} retains $29\%$ higher hidden surface recall than SAM 3D, the strongest baseline on this metric. Thus, post-hoc alignment alone cannot close the gap in missing geometry recovery.

\begin{table}[t]
\centering
\caption{\textbf{Post-hoc alignment.} We align predictions to partial observations using ICP with a similarity transform. Values in parentheses indicate changes in CD and H-Rec. relative to Tab.~\ref{tab:multimodal_completion}.}
\label{tab:input_icp}
\footnotesize
\renewcommand{\arraystretch}{1.08}
\setlength{\tabcolsep}{1.45pt}
\resizebox{\linewidth}{!}{%
\begin{tabular}{@{}lccccc@{}}
\toprule
Method & CD$\downarrow$ & F-Score$\uparrow$ & Comp.$\downarrow$ & H-Rec.$\uparrow$ & LPIPS-N$\downarrow$ \\
\midrule
ShapeR$^{\dagger}$~\cite{siddiqui2026shaper}
& \underline{7.08}\hspace{1.8pt}\raisebox{0.35pt}{\tiny$(+0.16)$} & \underline{79.88} & 4.05 & 61.33\hspace{1.8pt}\raisebox{0.35pt}{\tiny$(+0.22)$} & \underline{19.18} \\  

Hy3D-Omni~\cite{hunyuan3d2025omni}
& 12.48\hspace{1.8pt}\raisebox{0.35pt}{\tiny$(+0.70)$} & 62.26 & 5.64 & 37.91\hspace{1.8pt}\raisebox{0.35pt}{\tiny$(+2.51)$} & 26.36 \\  

SAM 3D$^{\dagger}$~\cite{sam3d}
& 11.12\hspace{1.8pt}\raisebox{0.35pt}{\tiny$(-3.43)$} & 72.40 & \underline{3.14} & \underline{72.17}\hspace{1.8pt}\raisebox{0.35pt}{\tiny$(+13.03)$} & 23.44 \\  

\midrule
\rowcolor{OursRow}
\textsc{AnyCo} (ours)
& \textbf{2.89}\hspace{1.8pt}\raisebox{0.35pt}{\tiny$(-0.01)$} & \textbf{95.50} & \textbf{1.28} & \textbf{92.74}\hspace{1.8pt}\raisebox{0.35pt}{\tiny$(+0.01)$} & \textbf{13.68} \\  

\bottomrule
\end{tabular}}
\vspace{0.7em}
\normalsize
\caption{\textbf{Choice of priors.} We evaluate \textsc{AnyCo} with two pretrained generative priors on \textit{Toys4K}, using images and partial point clouds.}
\label{tab:backbone}
\footnotesize
\renewcommand{\arraystretch}{1.08}
\setlength{\tabcolsep}{3pt}
\begin{tabular}{lccccc}
\toprule
Prior & CD $\downarrow$ & F-Score $\uparrow$ & Comp. $\downarrow$ & H-Rec. $\uparrow$ & LPIPS-N $\downarrow$ \\
\midrule

Direct3D-S2~\cite{direct3ds2}
& \underline{5.65} & \underline{87.17} & \underline{2.93} & \underline{77.93} & \underline{19.49} \\ 

\rowcolor{OursRow}
Trellis.2~\cite{trellis2}
& \textbf{2.90} & \textbf{95.52} & \textbf{1.30} & \textbf{92.73} & \textbf{13.79} \\

\bottomrule
\end{tabular}
\end{table}

\paragraph{Prior compatibility.}
Beyond Trellis.2, our formulation extends in principle to other 3D generative priors with spatially structured latent representations. To test its generality, we adapt  Direct3D-S2~\cite{direct3ds2} using the same formulation. Both variants complete shapes in the input coordinate frame without privileged canonicalization. Tab.~\ref{tab:backbone} shows that the Trellis.2 variant achieves $49\%$ lower CD, $19\%$ higher hidden surface recall, and $29\%$ lower LPIPS-N than Direct3D-S2. The Direct3D-S2 variant still achieves $18\%$ lower CD and higher hidden surface recall than ShapeR in Tab.~\ref{tab:multimodal_completion}. These results demonstrate compatibility beyond a single pretrained prior, while reconstruction quality depends on the underlying model. Additional results are provided in the \underline{Appendix}.

\endgroup
\vspace{-0.3em}
\section{Conclusion and Outlook}
\label{sec:conclusion}


We presented \textsc{AnyCo}, which adapts pretrained 3D generative priors for shape completion without privileged canonicalization. A foveated spatial representation accommodates unknown shape extent within the prior's grid while anchoring completion to the partial observation. Lightweight flow adaptation and geometric refinement recover missing geometry with high observation fidelity. Results with two generative priors show that shape knowledge learned in canonical coordinates can be reused in a spatial reference defined by partial observations. Adaptation uses less than $3\%$ as many assets as Trellis.2 pretraining. Experiments on synthetic objects, real scans, and geometry estimated from images demonstrate effective shape completion with and without image guidance. With image guidance, \textsc{AnyCo} achieves $58\%$ lower CD than the strongest generative baseline on Toys4K.

Several complete shapes may agree with the same partial observation yet differ substantially in their unobserved geometry. A plausible completion can therefore misrepresent the actual object. Future work could extend \textsc{AnyCo} to jointly estimate missing geometry and its uncertainty. Evaluation should consider both agreement with a single reference and the coherence of alternative completions consistent with the observations. Calibrating spatial uncertainty estimates against geometric error could help identify where additional measurements would be most informative. New observations could then refine both the reconstruction and its uncertainty estimates. The further we extend reconstruction beyond what we observe, the more important it becomes to quantify the uncertainty in what we infer.


\section*{LLM Usage Statement}
We used OpenAI Codex to assist with implementation, experiments, and manuscript editing. The authors reviewed its outputs and are responsible for the content of the paper.

\appendix
\section*{\LARGE Appendix}
\noindent In this appendix, we provide implementation details (\cref{app:implementation}) and present additional results and analyses (\cref{app:analyses}).

\renewcommand{\thefigure}{S\arabic{figure}}
\renewcommand{\theHfigure}{supp.\arabic{figure}}
\setcounter{figure}{0} 
\renewcommand{\thetable}{S\arabic{table}}
\renewcommand{\theHtable}{supp.\arabic{table}}
\setcounter{table}{0} 
\renewcommand{\theequation}{S\arabic{equation}}
\renewcommand{\theHequation}{supp.\arabic{equation}}
\setcounter{equation}{0} 



\section{Implementation Details}
\label{app:implementation}

\paragraph{Hyperparameters.}
For Trellis.2, we train only the additional input projection weights and LoRA adapters in the structure flow transformer's self-attention, cross-attention, and MLP layers. LoRA uses rank $r=64$ and unit scaling ($\alpha/r=1$). Our adaptation set contains 494,977 rendered views of 20,626 objects, including 4,485 from ABO, 6,669 from HSSD, and 9,472 from 3D-FUTURE. We train with AdamW for 10,000 steps using an effective batch size of 192. Peak learning rates are $10^{-3}$ for LoRA and $2\times10^{-3}$ for the projection. We retain geometric conditioning and drop image conditioning with probability $0.5$, supporting both modes in one checkpoint. The residual noise standard deviation at the data endpoint is $\sigma_{\min}=10^{-5}$. At inference, conditional generation uses 30 Euler steps with foveation radius $c=0.5$. We resample decoded occupancy logits onto the native grid and encode the occupancy. Refinement starts at noise level $\tau=0.5$ and uses 6 Euler steps with the frozen structure flow. We enforce observed occupancy during the last two steps through decoding and re-encoding, followed by an occupancy union. Mesh synthesis uses 12 steps at resolution 512, with image guidance scale $7.5$ when image conditioning is used. Direct3D-S2 uses 30 dense sampling steps, then 30 sparse refinement steps at resolution 512 and 15 at 1024.

\begin{figure*}[!t]
    \centering
    \includegraphics[width=\textwidth]{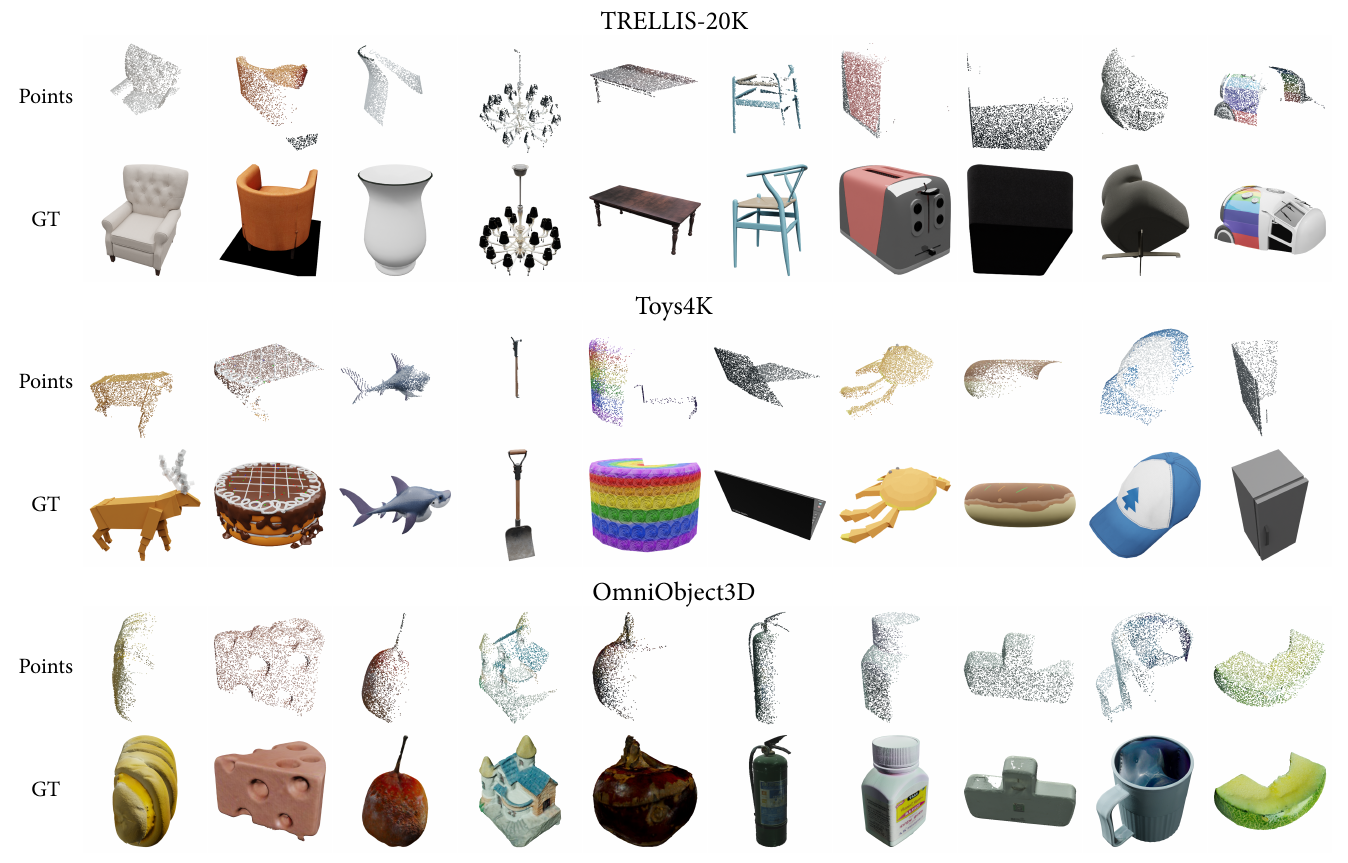}
    \caption{\textbf{Random examples from adaptation and evaluation datasets.} From top to bottom, we show ten randomly sampled objects from each of \textit{TRELLIS-20K}, \textit{Toys4K}, and \textit{OmniObject3D}. The first is our adaptation subset from \textit{TRELLIS-500K}, while the latter two are evaluation sets. Each partial point cloud is paired with its complete reference shape, shown with its original appearance. The examples illustrate the diversity of object geometry and observation coverage, including cases where the partial input reveals little of the complete shape's extent.}
    \label{fig:supp_datasets}
\end{figure*}

\paragraph{Evaluation protocol.}
Fig.~\ref{fig:supp_datasets} shows samples from our TRELLIS-20K adaptation set and the Toys4K and OmniObject3D test sets. All methods share 4,000 Toys4K object-view pairs for comparisons, ablations, alignment analysis, and prior evaluation. OmniObject3D partial point clouds come from the released depth maps. SAM~3D receives point maps in camera coordinates. We register \mbox{VGGT-$\Omega$} point clouds to the Toys4K reference before completion to resolve depth scale, excluding failed registrations. Predictions receive no subsequent alignment. On OmniObject3D, geometric distances are normalized by the reference bounding box's longest side for scoring only, without aligning predictions. For the coverage analysis on Toys4K, we define the missing ratio as the fraction of 50,000 reference surface samples more than $0.05$ from the nearest input point. For 45 of the 4,000 inputs, no reference samples satisfy this criterion. We exclude these inputs only when computing mean hidden surface recall. We average normal-map \mbox{PSNR-N} and \mbox{LPIPS-N} over eight shared views per input, then across inputs.

\section{Additional Analyses}
\label{app:analyses}

\begin{figure*}[!t]
    \centering
    \includegraphics[width=\textwidth]{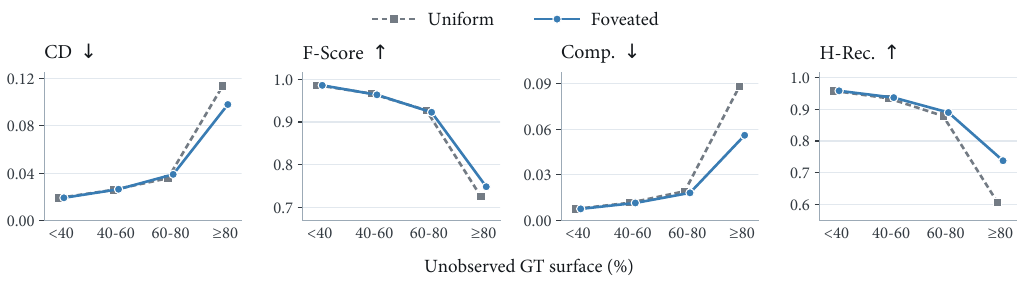}
    \caption{\textbf{Completion quality across observation coverage on \textit{Toys4K}.} We compare uniform and foveated models with image guidance, grouping inputs by the fraction of 50,000 reference surface samples more than $0.05$ from the nearest input point. The four bins contain 1,620, 1,394, 816, and 170 inputs, respectively. The models perform similarly when most of the shape is observed, but diverge as missing geometry increases. With at least $80\%$ of the surface missing, the foveated model recovers $73.8\%$ of hidden surfaces versus $60.5\%$ for the uniform model, while also achieving significantly lower CD and completeness error.}
    \label{fig:supp_mapping_coverage}
\end{figure*}

\paragraph{More ablations.}
The default foveation radius $c=0.5$ keeps all observed points within the uniformly scaled region. Among the three configurations in Tab.~\ref{tab:ablation_hparams}, it achieves the lowest CD and highest \mbox{F-Score}. At $c=0.7$, hidden surface recall increases by only $0.10$ percentage points, while CD rises by nearly $30\%$. Increasing $c$ expands the uniformly scaled region but reduces spatial resolution near the observation. Increasing the LoRA rank from 32 to 64 doubles the adapter parameter count and reduces CD by about $4\%$, with slightly higher \mbox{F-Score} and similar completeness error and hidden surface recall. Beyond these hyperparameter ablations, Fig.~\ref{fig:supp_mapping_coverage} compares uniform and foveated models across observation coverage levels. Their hidden surface recall is similar when most of the shape is visible, but the gap is largest when at least $80\%$ of the surface is missing. In this regime, the foveated model recovers $73.8\%$ of the hidden surface, compared with $60.5\%$ \mbox{for the uniform model}.

\begin{table}[!ht]
\centering
\caption{\textbf{Foveation radius and LoRA rank.} We compare three radius configurations and two LoRA ranks with partial geometry and image guidance. The default radius $c=0.5$ achieves the lowest CD and highest F-Score, while $c=0.7$ slightly improves hidden surface recall. Increasing the LoRA rank yields modest gains.}
\label{tab:ablation_hparams}
\footnotesize
\renewcommand{\arraystretch}{1.08}
\setlength{\tabcolsep}{4.5pt}
\begin{tabular}{lccccc}
\toprule
Setting & CD $\downarrow$ & F-Score $\uparrow$ & Comp. $\downarrow$ & H-Rec. $\uparrow$ & LPIPS-N $\downarrow$ \\
\midrule
$c=0.3$ & \underline{3.06} & 94.75 & \underline{1.34} & 91.98 & \underline{14.07} \\
\rowcolor{OursRow}
$c=0.5$ & \textbf{2.90} & \textbf{95.52} & \textbf{1.30} & \underline{92.73} & \textbf{13.79} \\
$c=0.7$ & 3.76 & \underline{95.19} & 1.38 & \textbf{92.83} & 16.32 \\
\midrule
$r=32$ & \underline{3.02} & \underline{95.39} & \textbf{1.30} & \underline{92.68} & \underline{13.89} \\
\rowcolor{OursRow}
$r=64$ & \textbf{2.90} & \textbf{95.52} & \textbf{1.30} & \textbf{92.73} & \textbf{13.79} \\
\bottomrule
\end{tabular}
\end{table}

\paragraph{More comparisons.}
We compare \textsc{AnyCo}, a generative approach, with deterministic baselines AdaPoinTr~\cite{yu2023adapointr}, ESCAPE~\cite{bekci2025escape}, and SIMECO~\cite{simeco} on Toys4K using partial point clouds alone. Input normalization uses only partial observations, and all predictions are evaluated in the input frame without further alignment. We use the 16,384 points returned by each baseline and sample 50,000 surface points from each \textsc{AnyCo} mesh. Tab.~\ref{tab:coverage_missing_bins} groups the shared test inputs by the fraction of the reference surface that is missing. Across all four groups, \textsc{AnyCo} achieves the lowest completeness error and highest hidden surface recall. Overall hidden surface recall reaches $78.0\%$, compared with $68.4\%$ for SIMECO. The gap widens to $20.05$ percentage points when at least $80\%$ of the reference surface is missing. Fig.~\ref{fig:partial_completion} shows that baselines often leave gaps in unobserved regions, whereas \textsc{AnyCo} recovers missing surfaces that more closely follow the reference geometry.%
\iftoggle{cvprfinal}{}{\linelabel{ln:supp-comparisons-end}}

\newsavebox{\suppcomparisonfigure}
\begin{lrbox}{\suppcomparisonfigure}
\begin{minipage}{\columnwidth}
\centering
\captionsetup{type=figure}
\includegraphics[width=\linewidth]{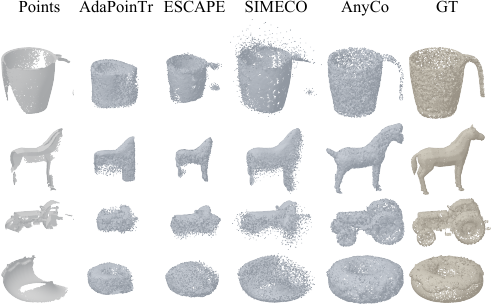}
\caption{\textbf{Partial-only comparison on \textit{Toys4K}.} \textsc{AnyCo} recovers surfaces where baselines leave gaps. We sample points from the \textsc{AnyCo} and GT meshes and match the point count across columns.}
\label{fig:partial_completion}\par
\end{minipage}
\end{lrbox}

\newsavebox{\suppfailurefigure}
\begin{lrbox}{\suppfailurefigure}
\begin{minipage}{\columnwidth}
\centering
\captionsetup{type=figure}
\includegraphics[width=\linewidth]{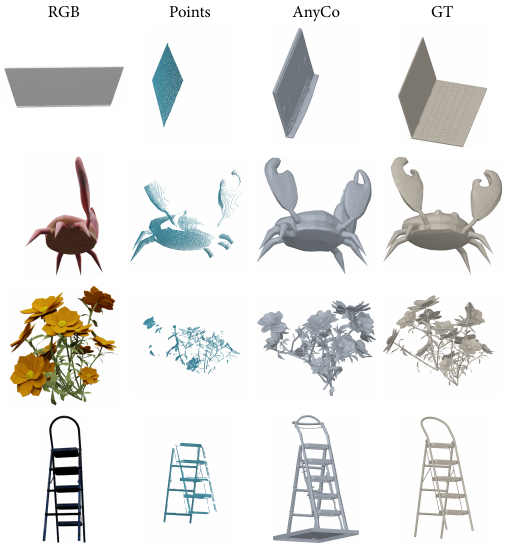}
\caption{\textbf{Failure cases.} Partial observations can leave hidden geometry ambiguous, leading to plausible completions that differ from the reference. \textsc{AnyCo} may recover the overall structure while misrepresenting missing parts or introducing spurious geometry.}
\label{fig:failure_cases}\par
\end{minipage}
\end{lrbox}

\begin{table*}[p]
{\centering
\caption{\textbf{Surface coverage on \textit{Toys4K} from partial geometry alone.} We report overall and per-bin averages using the four missing-surface bins defined in Fig.~\ref{fig:supp_mapping_coverage}. \textsc{AnyCo} consistently recovers more missing geometry, even from severely incomplete observations.}
\label{tab:coverage_missing_bins}
\footnotesize
\renewcommand{\arraystretch}{1.08}
\setlength{\tabcolsep}{6.5pt}
\begin{tabular}{l*{10}{c}}
\toprule
\multirow{2}{*}{Method} & \multicolumn{5}{c}{H-Rec.$\uparrow$ (\%)} & \multicolumn{5}{c}{Comp.$\downarrow$ ($\times100$)} \\
\cmidrule(lr){2-6}\cmidrule(lr){7-11}
 & All & $<40$ & $[40,60)$ & $[60,80)$ & $\geq80$ & All & $<40$ & $[40,60)$ & $[60,80)$ & $\geq80$ \\
\midrule
AdaPoinTr~\cite{yu2023adapointr} & 31.10 & 42.76 & 28.99 & 17.17 & 7.12 & 8.96 & 4.73 & 8.43 & 14.18 & 28.61 \\
ESCAPE~\cite{bekci2025escape} & 37.63 & 46.82 & 38.95 & 23.43 & 9.81 & 7.87 & 4.45 & 7.24 & 12.11 & 25.39 \\
SIMECO~\cite{simeco} & \underline{68.39} & \underline{75.90} & \underline{73.37} & \underline{54.48} & \underline{24.89} & \underline{3.31} & \underline{1.49} & \underline{2.72} & \underline{5.46} & \underline{15.21} \\
\rowcolor{OursRow}
\textsc{AnyCo} (ours) & \textbf{78.00} & \textbf{84.97} & \textbf{79.73} & \textbf{68.45} & \textbf{44.94} & \textbf{2.46} & \textbf{1.11} & \textbf{2.03} & \textbf{3.83} & \textbf{12.19} \\
\bottomrule
\end{tabular}\par}

\vspace{16pt}
\noindent\begin{minipage}[t]{\columnwidth}
\vspace{0pt}
\noindent\usebox{\suppcomparisonfigure}\par
\smallskip

\iftoggle{cvprfinal}{}{%
  \internallinenumbers[1]%
  \renewcommand{\LineNumber}{%
    \let\ref\getrefnumber
    \linerefp[\arabic{linenumber}]{ln:supp-comparisons-end}}%
}
\paragraph{Failure cases.}
Fig.~\ref{fig:failure_cases} shows that agreement with the partial observation does not guarantee agreement with the complete reference. Seen mostly from behind, the laptop gives little indication of its opening angle, and \textsc{AnyCo} places the keyboard nearly flush with the screen. The edge-on view of the crab hides the gap between the tips of one pincer, and the prediction closes that gap. Several arrangements fit the visible stems and blossoms of the bouquet, and the model produces a plausible one that differs from the reference. Extra surfaces can also appear when much of an object is visible. \textsc{AnyCo} recovers the ladder frame but adds a plate beneath its feet.

\paragraph{Computational cost.}
Adapting the Trellis.2 structure flow took about 35~hours on $8\times$~NVIDIA A100 GPUs. Tab.~\ref{tab:inference_time} compares end-to-end inference times for completion from an image and a partial point cloud. We benchmark all methods on the same 100 randomly sampled Toys4K inputs using NVIDIA A40 GPUs at batch size one. We start timing with both inputs in memory and stop when the output mesh is ready. \textsc{AnyCo} averages 30.34~seconds per shape, compared with 32.71~seconds for ShapeR.
\end{minipage}\hfill
\begin{minipage}[t]{\columnwidth}
\vspace{0pt}
\noindent\usebox{\suppfailurefigure}\par
\medskip
\centering
\captionsetup{type=table}
\caption{\textbf{Average inference time per shape.} For each of 100 randomly sampled \textit{Toys4K} object-view pairs, we run all four methods separately on an NVIDIA A40 GPU at batch size~1. Times exclude model loading, warm-up, mesh export, and evaluation.}
\label{tab:inference_time}
\vspace{8pt}
\footnotesize
\renewcommand{\arraystretch}{1.08}
\setlength{\tabcolsep}{7pt}
\begin{tabular}{lc}
\toprule
Method & Avg. time (s/shape)$\downarrow$ \\
\midrule
SAM~3D & \textbf{14.41} \\
Hy3D-Omni & 97.85 \\
ShapeR & 32.71 \\
\rowcolor{OursRow}
\textbf{\textsc{AnyCo} (ours)} & \underline{30.34} \\
\bottomrule
\end{tabular}
\end{minipage}
\end{table*}

\onecolumn
\twocolumn
{
    \small
    \bibliographystyle{ieeenat_fullname}
    \bibliography{main}

@String(CVPR= {IEEE Conf. Comput. Vis. Pattern Recog.})

@String(ICCV= {Int. Conf. Comput. Vis.})

@String(ECCV= {Eur. Conf. Comput. Vis.})

@String(ICLR = {Int. Conf. Learn. Represent.})

@String(AAAI = {AAAI})

@String(CVPR  = {CVPR})

@String(ICCV  = {ICCV})

@String(ECCV  = {ECCV})

@String(ICLR  = {ICLR})

@inproceedings{yuan2018pcn,
  author       = {Yuan, Wentao and Khot, Tejas and Held, David and Mertz, Christoph and Hebert, Martial},
  title        = {{PCN}: Point Completion Network},
  booktitle    = {International Conference on 3D Vision (3DV)},
  pages        = {728--737},
  year         = {2018},
  doi          = {10.1109/3DV.2018.00088}
}

@inproceedings{yu2021pointr,
  author    = {Yu, Xumin and Rao, Yongming and Wang, Ziyi and Liu, Zuyan and Lu, Jiwen and Zhou, Jie},
  title     = {{PoinTr}: Diverse Point Cloud Completion With Geometry-Aware Transformers},
  booktitle = {Proceedings of the IEEE/CVF International Conference on Computer Vision (ICCV)},
  pages     = {12498--12507},
  year      = {2021}
}

@article{yu2023adapointr,
  author  = {Yu, Xumin and Rao, Yongming and Wang, Ziyi and Lu, Jiwen and Zhou, Jie},
  title   = {{AdaPoinTr}: Diverse Point Cloud Completion With Adaptive Geometry-Aware Transformers},
  journal = {IEEE Transactions on Pattern Analysis and Machine Intelligence},
  volume  = {45},
  number  = {12},
  pages   = {14114--14130},
  year    = {2023},
  doi     = {10.1109/TPAMI.2023.3309253}
}

@inproceedings{chen2023anchorformer,
  author    = {Chen, Zhikai and Long, Fuchen and Qiu, Zhaofan and Yao, Ting and Zhou, Wengang and Luo, Jiebo and Mei, Tao},
  title     = {{AnchorFormer}: Point Cloud Completion From Discriminative Nodes},
  booktitle = {Proceedings of the IEEE/CVF Conference on Computer Vision and Pattern Recognition (CVPR)},
  pages     = {13581--13590},
  year      = {2023}
}

@inproceedings{cheng2023sdfusion,
  author    = {Cheng, Yen-Chi and Lee, Hsin-Ying and Tulyakov, Sergey and Schwing, Alexander G. and Gui, Liang-Yan},
  title     = {{SDFusion}: Multimodal {3D} Shape Completion, Reconstruction, and Generation},
  booktitle = {Proceedings of the IEEE/CVF Conference on Computer Vision and Pattern Recognition (CVPR)},
  pages     = {4456--4465},
  year      = {2023}
}

@inproceedings{chu2023diffcomplete,
  author    = {Chu, Ruihang and Xie, Enze and Mo, Shentong and Li, Zhenguo and Nie{\ss}ner, Matthias and Fu, Chi-Wing and Jia, Jiaya},
  title     = {{DiffComplete}: Diffusion-Based Generative {3D} Shape Completion},
  booktitle = {Advances in Neural Information Processing Systems},
  volume    = {36},
  pages     = {75951--75966},
  year      = {2023}
}

@inproceedings{wei2025pcdreamer,
  author    = {Wei, Guangshun and Feng, Yuan and Ma, Long and Wang, Chen and Zhou, Yuanfeng and Li, Changjian},
  title     = {{PCDreamer}: Point Cloud Completion Through Multi-View Diffusion Priors},
  booktitle = {Proceedings of the IEEE/CVF Conference on Computer Vision and Pattern Recognition (CVPR)},
  pages     = {27243--27253},
  year      = {2025},
  doi       = {10.1109/CVPR52734.2025.02537}
}

@article{hunyuan3d2025omni,
  author        = {{Tencent Hunyuan3D Team}},
  title         = {{Hunyuan3D-Omni}: A Unified Framework for Controllable Generation of {3D} Assets},
  journal = {arXiv preprint arXiv:2509.21245},
  year          = {2025},
  eprint        = {2509.21245},
  archivePrefix = {arXiv},
  primaryClass  = {cs.CV}
}

@inproceedings{siddiqui2026shaper,
  author    = {Siddiqui, Yawar and Frost, Duncan and Aroudj, Samir and Avetisyan, Armen and Howard-Jenkins, Henry and DeTone, Daniel and Moulon, Pierre and Wu, Qirui and Li, Zhengqin and Straub, Julian and Newcombe, Richard and Engel, Jakob},
  title     = {{ShapeR}: Robust Conditional {3D} Shape Generation from Casual Captures},
  booktitle = {Proceedings of the IEEE/CVF Conference on Computer Vision and Pattern Recognition (CVPR)},
  pages     = {27157--27168},
  year      = {2026}
}

@inproceedings{sajnani2022condor,
  author    = {Sajnani, Rahul and Poulenard, Adrien and Jain, Jivitesh and Dua, Radhika and Guibas, Leonidas J. and Sridhar, Srinath},
  title     = {{ConDor}: Self-Supervised Canonicalization of {3D} Pose for Partial Shapes},
  booktitle = {Proceedings of the IEEE/CVF Conference on Computer Vision and Pattern Recognition (CVPR)},
  pages     = {16969--16979},
  year      = {2022}
}

@article{xu2024pclc,
  author  = {Xu, Hanmo and Shuai, Qingyao and Chen, Xuejin},
  title   = {{PCLC-Net}: Point Cloud Completion in Arbitrary Poses with Learnable Canonical Space},
  journal = {Computer Graphics Forum},
  volume  = {43},
  number  = {7},
  pages   = {e15217},
  year    = {2024},
  doi     = {10.1111/cgf.15217}
}

@inproceedings{wu2022equivpcn,
  author       = {Wu, Hang and Miao, Yubin},
  title        = {{SO}(3) Rotation Equivariant Point Cloud Completion using Attention-Based Vector Neurons},
  booktitle    = {International Conference on 3D Vision (3DV)},
  pages        = {280--290},
  year         = {2022},
  doi          = {10.1109/3DV57658.2022.00040}
}

@inproceedings{bekci2025escape,
  author    = {Bekci, Burak and Navab, Nassir and Tombari, Federico and Saleh, Mahdi},
  title     = {{ESCAPE}: Equivariant Shape Completion via Anchor Point Encoding},
  booktitle = {Proceedings of the IEEE/CVF Conference on Computer Vision and Pattern Recognition (CVPR)},
  pages     = {6480--6489},
  year      = {2025},
  doi       = {10.1109/CVPR52734.2025.00607}
}

@inproceedings{trellis,
  author    = {Xiang, Jianfeng and Lv, Zelong and Xu, Sicheng and Deng, Yu and Wang, Ruicheng and Zhang, Bowen and Chen, Dong and Tong, Xin and Yang, Jiaolong},
  title     = {Structured {3D} Latents for Scalable and Versatile {3D} Generation},
  booktitle = {Proceedings of the IEEE/CVF Conference on Computer Vision and Pattern Recognition (CVPR)},
  pages     = {21469--21480},
  year      = {2025},
  doi       = {10.1109/CVPR52734.2025.02000}
}

@inproceedings{trellis2,
  author       = {Xiang, Jianfeng and Chen, Xiaoxue and Xu, Sicheng and Wang, Ruicheng and Lv, Zelong and Deng, Yu and Zhu, Hongyuan and Dong, Yue and Zhao, Hao and Yuan, Nicholas Jing and Yang, Jiaolong},
  title        = {Native and Compact Structured Latents for {3D} Generation},
  booktitle    = {Proceedings of the IEEE/CVF Conference on Computer Vision and Pattern Recognition (CVPR)},
  year         = {2026},
  url          = {https://openaccess.thecvf.com/content/CVPR2026/html/Xiang_Native_and_Compact_Structured_Latents_for_3D_Generation_CVPR_2026_paper.html},
  pages        = {14419--14429}
}

@article{hunyuan3d,
  author        = {{Tencent Hunyuan3D Team}},
  title         = {{Hunyuan3D 2.0}: Scaling Diffusion Models for High Resolution Textured {3D} Assets Generation},
  journal = {arXiv preprint arXiv:2501.12202},
  year          = {2025},
  eprint        = {2501.12202},
  archivePrefix = {arXiv},
  primaryClass  = {cs.CV}
}

@inproceedings{points2three,
  author    = {Xia, Jiatong and Duan, Zicheng and van den Hengel, Anton and Liu, Lingqiao},
  title     = {{Points-to-3D}: Structure-Aware {3D} Generation with Point Cloud Priors},
  booktitle = {Proceedings of the IEEE/CVF Conference on Computer Vision and Pattern Recognition (CVPR)},
  pages     = {19928--19939},
  year      = {2026}
}

@inproceedings{axolotl3d,
  author    = {Hu, Anita and Shugrina, Maria},
  title     = {{Axolotl3D}: a Unified Framework for Faithful {3D} Shape Completion},
  booktitle = {European Conference on Computer Vision (ECCV)},
  year      = {2026},
  pages = {1--20},
  doi = {10.1007/978-3-032-37211-6_1}
}

@inproceedings{simeco,
  author       = {Wang, Yuqing and Chen, Zhaiyu and Zhu, Xiao Xiang},
  title        = {Learning Generalizable Shape Completion with {SIM}(3) Equivariance},
  booktitle    = {Advances in Neural Information Processing Systems},
  volume       = {38},
  pages        = {24300--24329},
  year         = {2025},
  doi          = {10.52202/085713-0821},
  url          = {https://proceedings.neurips.cc/paper_files/paper/2025/hash/22f61e7079302f67f633ab1fc19bf8dc-Abstract-Conference.html}
}

@inproceedings{sam3d,
  author        = {Chen, Xingyu and Chu, Fu-Jen and Gleize, Pierre and Liang, Kevin J. and Sax, Alexander and Tang, Hao and Wang, Weiyao and Guo, Michelle and Hardin, Thibaut and Li, Xiang and Lin, Aohan and Liu, Jia-Wei and Ma, Ziqi and Sagar, Anushka and Song, Bowen and Wang, Xiaodong and Yang, Jianing and Zhang, Bowen and Doll{\'a}r, Piotr and Gkioxari, Georgia and Feiszli, Matt and Malik, Jitendra},
  title         = {{SAM 3D}: {3Dfy} Anything in Images},
  year          = {2026},
  booktitle = {Proceedings of the IEEE/CVF Conference on Computer Vision and Pattern Recognition (CVPR)},
  pages = {7220--7232},
  url = {https://openaccess.thecvf.com/content/CVPR2026/html/Chen_SAM_3D_3Dfy_Anything_in_Images_CVPR_2026_paper.html}
}

@inproceedings{vggtomega,
  author    = {Wang, Jianyuan and Chen, Minghao and Zhang, Shangzhan and Karaev, Nikita and Sch{\"o}nberger, Johannes and Labatut, Patrick and Bojanowski, Piotr and Novotny, David and Vedaldi, Andrea and Rupprecht, Christian},
  title     = {{VGGT-$\Omega$}},
  booktitle = {Proceedings of the IEEE/CVF Conference on Computer Vision and Pattern Recognition (CVPR)},
  year      = {2026},
  pages = {21486--21499},
  url = {https://openaccess.thecvf.com/content/CVPR2026/html/Wang_VGGT-ohm_CVPR_2026_paper.html}
}

@inproceedings{lascomp,
  author    = {Yan, Weilong and Li, Haipeng and Xu, Hao and Ye, Nianjin and Ai, Yihao and Liu, Shuaicheng and Hu, Jingyu},
  title     = {{LaS-Comp}: Zero-shot {3D} Completion with Latent-Spatial Consistency},
  booktitle = {Proceedings of the IEEE/CVF Conference on Computer Vision and Pattern Recognition (CVPR)},
  year      = {2026},
  pages = {7588--7599}
}

@inproceedings{direct3ds2,
  author       = {Wu, Shuang and Lin, Youtian and Zhang, Feihu and Zeng, Yifei and Yang, Yikang and Bao, Yajie and Qian, Jiachen and Zhu, Siyu and Cao, Xun and Torr, Philip H. S. and Yao, Yao},
  title        = {{Direct3D-S2}: Gigascale {3D} Generation Made Easy with Spatial Sparse Attention},
  year         = {2025},
  booktitle    = {Advances in Neural Information Processing Systems},
  volume       = {38},
  pages        = {170778--170804},
  doi          = {10.52202/085713-5688},
  url          = {https://proceedings.neurips.cc/paper_files/paper/2025/hash/f9666a092153f281b5116cd1f64b5c91-Abstract-Conference.html}
}

@inproceedings{varley2017shape,
  author    = {Varley, Jacob and DeChant, Chad and Richardson, Adam and Ruales, Joaqu{\'i}n and Allen, Peter K.},
  title     = {Shape Completion Enabled Robotic Grasping},
  booktitle = {IEEE/RSJ International Conference on Intelligent Robots and Systems (IROS)},
  pages     = {2442--2447},
  year      = {2017},
  doi       = {10.1109/IROS.2017.8206060}
}

@inproceedings{zheng2024towards,
  author    = {Zheng, Chaoda and Wang, Feng and Wang, Naiyan and Cui, Shuguang and Li, Zhen},
  title     = {Towards Flexible {3D} Perception: Object-Centric Occupancy Completion Augments {3D} Object Detection},
  booktitle = {Advances in Neural Information Processing Systems},
  volume    = {37},
  year      = {2024},
  doi       = {10.52202/079017-3684},
  pages = {116060--116083}
}

@inproceedings{tabib2023defi,
  author    = {Tabib, Ramesh Ashok and Hegde, Dikshit and Anvekar, Tejas and Mudenagudi, Uma},
  title     = {{DeFi}: Detection and Filling of Holes in Point Clouds Towards Restoration of Digitized Cultural Heritage Models},
  booktitle = {Proceedings of the IEEE/CVF International Conference on Computer Vision (ICCV) Workshops},
  pages     = {1603--1612},
  year      = {2023},
  doi       = {10.1109/ICCVW60793.2023.00175}
}

@inproceedings{stojanov2021toys4k,
  author    = {Stojanov, Stefan and Thai, Anh and Rehg, James M.},
  title     = {Using Shape to Categorize: Low-Shot Learning with an Explicit Shape Bias},
  booktitle = {Proceedings of the IEEE/CVF Conference on Computer Vision and Pattern Recognition (CVPR)},
  pages     = {1798--1808},
  year      = {2021}
}

@inproceedings{wu2023omniobject3d,
  author    = {Wu, Tong and Zhang, Jiarui and Fu, Xiao and Wang, Yuxin and Ren, Jiawei and Pan, Liang and Wu, Wayne and Yang, Lei and Wang, Jiaqi and Qian, Chen and Lin, Dahua and Liu, Ziwei},
  title     = {{OmniObject3D}: Large-Vocabulary {3D} Object Dataset for Realistic Perception, Reconstruction and Generation},
  booktitle = {Proceedings of the IEEE/CVF Conference on Computer Vision and Pattern Recognition (CVPR)},
  pages     = {803--814},
  year      = {2023}
}

@inproceedings{yeshwanth2023scannetpp,
  author    = {Yeshwanth, Chandan and Liu, Yueh-Cheng and Nie{\ss}ner, Matthias and Dai, Angela},
  title     = {{ScanNet++}: A High-Fidelity Dataset of {3D} Indoor Scenes},
  booktitle = {Proceedings of the IEEE/CVF International Conference on Computer Vision (ICCV)},
  pages     = {12--22},
  year      = {2023}
}

@inproceedings{spacecontrol,
  author       = {Fedele, Elisabetta and Engelmann, Francis and Huang, Ian and Litany, Or and Pollefeys, Marc and Guibas, Leonidas},
  title        = {{SpaceControl}: Introducing Test-Time Spatial Control to {3D} Generative Modeling},
  booktitle    = {International Conference on Learning Representations (ICLR)},
  year         = {2026},
  url          = {https://proceedings.iclr.cc/paper_files/paper/2026/hash/c3dd836513a9c1e1be8cb6590083e7c6-Abstract-Conference.html},
  pages        = {120439--120456}
}

@inproceedings{barron2022mipnerf360,
  author    = {Barron, Jonathan T. and Mildenhall, Ben and Verbin, Dor and Srinivasan, Pratul P. and Hedman, Peter},
  title     = {{Mip-NeRF 360}: Unbounded Anti-Aliased Neural Radiance Fields},
  booktitle = {Proceedings of the IEEE/CVF Conference on Computer Vision and Pattern Recognition (CVPR)},
  pages     = {5470--5479},
  year      = {2022}
}

@inproceedings{hu2022lora,
  author = {Hu, Edward J. and Shen, Yelong and Wallis, Phillip and Allen-Zhu, Zeyuan and Li, Yuanzhi and Wang, Shean and Wang, Lu and Chen, Weizhu},
  title = {{LoRA}: Low-Rank Adaptation of Large Language Models},
  booktitle = {International Conference on Learning Representations (ICLR)},
  year = {2022},
  url = {https://arxiv.org/abs/2106.09685}
}

@inproceedings{lipman2023flowmatching,
  author = {Lipman, Yaron and Chen, Ricky T. Q. and Ben-Hamu, Heli and Nickel, Maximilian and Le, Matt},
  title = {Flow Matching for Generative Modeling},
  booktitle = {International Conference on Learning Representations (ICLR)},
  year = {2023},
  url = {https://arxiv.org/abs/2210.02747}
}

@article{simeoni2025dinov3,
  author       = {Sim{\'e}oni, Oriane and Vo, Huy V. and Seitzer, Maximilian and Baldassarre, Federico and Oquab, Maxime and Jose, Cijo and Khalidov, Vasil and Szafraniec, Marc and Yi, Seungeun and Ramamonjisoa, Micha{\"e}l and Massa, Francisco and Haziza, Daniel and Wehrstedt, Luca and Wang, Jianyuan and Darcet, Timoth{\'e}e and Moutakanni, Th{\'e}o and Sentana, Leonel and Roberts, Claire and Vedaldi, Andrea and Tolan, Jamie and Brandt, John and Couprie, Camille and Mairal, Julien and J{\'e}gou, Herv{\'e} and Labatut, Patrick and Bojanowski, Piotr},
  title        = {{DINOv3}},
  journal      = {Transactions on Machine Learning Research},
  year         = {2026},
  url          = {https://openreview.net/forum?id=2NlGyqNjns}
}

@inproceedings{tchapmi2019topnet,
  author       = {Tchapmi, Lyne P. and Kosaraju, Vineet and Rezatofighi, Hamid and Reid, Ian and Savarese, Silvio},
  title        = {{TopNet}: Structural Point Cloud Decoder},
  booktitle    = {Proceedings of the IEEE/CVF Conference on Computer Vision and Pattern Recognition (CVPR)},
  year         = {2019},
  pages        = {383--392},
  url          = {https://openaccess.thecvf.com/content_CVPR_2019/html/Tchapmi_TopNet_Structural_Point_Cloud_Decoder_CVPR_2019_paper.html}
}

@inproceedings{xie2020grnet,
  author       = {Xie, Haozhe and Yao, Hongxun and Zhou, Shangchen and Mao, Jiageng and Zhang, Shengping and Sun, Wenxiu},
  title        = {{GRNet}: Gridding Residual Network for Dense Point Cloud Completion},
  booktitle    = {European Conference on Computer Vision (ECCV)},
  year         = {2020},
  url          = {https://www.ecva.net/papers/eccv_2020/papers_ECCV/html/798_ECCV_2020_paper.php},
  pages        = {365--381},
  doi          = {10.1007/978-3-030-58545-7_21}
}

@inproceedings{xiang2021snowflakenet,
  author       = {Xiang, Peng and Wen, Xin and Liu, Yu-Shen and Cao, Yan-Pei and Wan, Pengfei and Zheng, Wen and Han, Zhizhong},
  title        = {{SnowflakeNet}: Point Cloud Completion by Snowflake Point Deconvolution With {Skip-Transformer}},
  booktitle    = {Proceedings of the IEEE/CVF International Conference on Computer Vision (ICCV)},
  year         = {2021},
  url          = {https://openaccess.thecvf.com/content/ICCV2021/html/Xiang_SnowflakeNet_Point_Cloud_Completion_by_Snowflake_Point_Deconvolution_With_Skip-Transformer_ICCV_2021_paper.html},
  pages        = {5499--5509}
}

@inproceedings{zhou2022seedformer,
  author       = {Zhou, Haoran and Cao, Yun and Chu, Wenqing and Zhu, Junwei and Lu, Tong and Tai, Ying and Wang, Chengjie},
  title        = {{SeedFormer}: Patch Seeds Based Point Cloud Completion with Upsample Transformer},
  booktitle    = {European Conference on Computer Vision (ECCV)},
  year         = {2022},
  url          = {https://www.ecva.net/papers/eccv_2022/papers_ECCV/html/5127_ECCV_2022_paper.php},
  pages        = {416--432},
  doi          = {10.1007/978-3-031-20062-5_24}
}

@inproceedings{wen2020sanet,
  author       = {Wen, Xin and Li, Tianyang and Han, Zhizhong and Liu, Yu-Shen},
  title        = {Point Cloud Completion by Skip-Attention Network with Hierarchical Folding},
  booktitle    = {Proceedings of the IEEE/CVF Conference on Computer Vision and Pattern Recognition (CVPR)},
  year         = {2020},
  url          = {https://arxiv.org/abs/2005.03871},
  pages        = {1939--1948}
}

@inproceedings{mescheder2019occupancy,
  author       = {Mescheder, Lars and Oechsle, Michael and Niemeyer, Michael and Nowozin, Sebastian and Geiger, Andreas},
  title        = {Occupancy Networks: Learning {3D} Reconstruction in Function Space},
  booktitle    = {Proceedings of the IEEE/CVF Conference on Computer Vision and Pattern Recognition (CVPR)},
  year         = {2019},
  url          = {https://openaccess.thecvf.com/content_CVPR_2019/html/Mescheder_Occupancy_Networks_Learning_3D_Reconstruction_in_Function_Space_CVPR_2019_paper.html},
  pages        = {4460--4470}
}

@inproceedings{park2019deepsdf,
  author       = {Park, Jeong Joon and Florence, Peter and Straub, Julian and Newcombe, Richard and Lovegrove, Steven},
  title        = {{DeepSDF}: Learning Continuous Signed Distance Functions for Shape Representation},
  booktitle    = {Proceedings of the IEEE/CVF Conference on Computer Vision and Pattern Recognition (CVPR)},
  year         = {2019},
  url          = {https://arxiv.org/abs/1901.05103},
  pages        = {165--174}
}

@inproceedings{peng2020convonet,
  author       = {Peng, Songyou and Niemeyer, Michael and Mescheder, Lars and Pollefeys, Marc and Geiger, Andreas},
  title        = {Convolutional Occupancy Networks},
  booktitle    = {European Conference on Computer Vision (ECCV)},
  year         = {2020},
  url          = {https://arxiv.org/abs/2003.04618},
  pages        = {523--540}
}

@inproceedings{yan2022shapeformer,
  author       = {Yan, Xingguang and Lin, Liqiang and Mitra, Niloy J. and Lischinski, Dani and Cohen-Or, Daniel and Huang, Hui},
  title        = {{ShapeFormer}: Transformer-Based Shape Completion via Sparse Representation},
  booktitle    = {Proceedings of the IEEE/CVF Conference on Computer Vision and Pattern Recognition (CVPR)},
  year         = {2022},
  pages        = {6239--6249},
  url          = {https://openaccess.thecvf.com/content/CVPR2022/html/Yan_ShapeFormer_Transformer-Based_Shape_Completion_via_Sparse_Representation_CVPR_2022_paper.html}
}

@inproceedings{mittal2022autosdf,
  author       = {Mittal, Paritosh and Cheng, Yen-Chi and Singh, Maneesh and Tulsiani, Shubham},
  title        = {{AutoSDF}: Shape Priors for {3D} Completion, Reconstruction and Generation},
  booktitle    = {Proceedings of the IEEE/CVF Conference on Computer Vision and Pattern Recognition (CVPR)},
  year         = {2022},
  url          = {https://arxiv.org/abs/2203.09516},
  pages        = {306--315}
}

@inproceedings{chou2023diffusionsdf,
  author       = {Chou, Gene and Bahat, Yuval and Heide, Felix},
  title        = {{Diffusion-SDF}: Conditional Generative Modeling of Signed Distance Functions},
  booktitle    = {Proceedings of the IEEE/CVF International Conference on Computer Vision (ICCV)},
  year         = {2023},
  pages        = {2262--2272},
  url          = {https://openaccess.thecvf.com/content/ICCV2023/html/Chou_Diffusion-SDF_Conditional_Generative_Modeling_of_Signed_Distance_Functions_ICCV_2023_paper.html}
}

@inproceedings{zeng2022lion,
  author       = {Zeng, Xiaohui and Vahdat, Arash and Williams, Francis and Gojcic, Zan and Litany, Or and Fidler, Sanja and Kreis, Karsten},
  title        = {{LION}: Latent Point Diffusion Models for {3D} Shape Generation},
  booktitle    = {Advances in Neural Information Processing Systems},
  volume       = {35},
  year         = {2022},
  url          = {https://proceedings.neurips.cc/paper_files/paper/2022/hash/40e56dabe12095a5fc44a6e4c3835948-Abstract-Conference.html},
  pages        = {10021--10039}
}

@inproceedings{zhou2021pvd,
  author       = {Zhou, Linqi and Du, Yilun and Wu, Jiajun},
  title        = {{3D} Shape Generation and Completion Through Point-Voxel Diffusion},
  booktitle    = {Proceedings of the IEEE/CVF International Conference on Computer Vision (ICCV)},
  year         = {2021},
  pages        = {5826--5835},
  url          = {https://openaccess.thecvf.com/content/ICCV2021/html/Zhou_3D_Shape_Generation_and_Completion_Through_Point-Voxel_Diffusion_ICCV_2021_paper.html}
}

@article{zhang2023shape2vecset,
  author       = {Zhang, Biao and Tang, Jiapeng and Nie{\ss}ner, Matthias and Wonka, Peter},
  title        = {{3DShape2VecSet}: A {3D} Shape Representation for Neural Fields and Generative Diffusion Models},
  journal      = {ACM Transactions on Graphics},
  volume       = {42},
  number       = {4},
  articleno    = {92},
  year         = {2023},
  doi          = {10.1145/3592442},
  url          = {https://doi.org/10.1145/3592442},
  pages        = {92:1--92:16}
}

@article{nichol2022pointe,
  author       = {Nichol, Alex and Jun, Heewoo and Dhariwal, Prafulla and Mishkin, Pamela and Chen, Mark},
  title        = {{Point-E}: A System for Generating {3D} Point Clouds from Complex Prompts},
  journal      = {arXiv preprint arXiv:2212.08751},
  year         = {2022},
  eprint       = {2212.08751},
  archivePrefix= {arXiv},
  url          = {https://arxiv.org/abs/2212.08751}
}

@article{jun2023shape,
  author       = {Jun, Heewoo and Nichol, Alex},
  title        = {{Shap-E}: Generating Conditional {3D} Implicit Functions},
  journal      = {arXiv preprint arXiv:2305.02463},
  year         = {2023},
  eprint       = {2305.02463},
  archivePrefix= {arXiv},
  url          = {https://arxiv.org/abs/2305.02463}
}

@inproceedings{zhao2023michelangelo,
  author       = {Zhao, Zibo and Liu, Wen and Chen, Xin and Zeng, Xianfang and Wang, Rui and Cheng, Pei and Fu, Bin and Chen, Tao and Yu, Gang and Gao, Shenghua},
  title        = {{Michelangelo}: Conditional {3D} Shape Generation based on Shape-Image-Text Aligned Latent Representation},
  booktitle    = {Advances in Neural Information Processing Systems},
  volume       = {36},
  year         = {2023},
  url          = {https://proceedings.neurips.cc/paper_files/paper/2023/hash/ea1a7f7bc0fc14142106a84c94c826d0-Abstract-Conference.html},
  pages        = {73969--73982}
}

@article{zhang2024clay,
  author       = {Zhang, Longwen and Wang, Ziyu and Zhang, Qixuan and Qiu, Qiwei and Pang, Anqi and Jiang, Haoran and Yang, Wei and Xu, Lan and Yu, Jingyi},
  title        = {{CLAY}: A Controllable Large-scale Generative Model for Creating High-quality {3D} Assets},
  journal      = {ACM Transactions on Graphics},
  year         = {2024},
  url          = {https://doi.org/10.1145/3658146},
  volume       = {43},
  number       = {4},
  pages        = {120:1--120:20},
  doi          = {10.1145/3658146}
}

@article{li2025triposg,
  author       = {Li, Yangguang and Zou, Zi-Xin and Liu, Zexiang and Wang, Dehu and Liang, Yuan and Yu, Zhipeng and Liu, Xingchao and Guo, Yuan-Chen and Liang, Ding and Ouyang, Wanli and Cao, Yan-Pei},
  title        = {{TripoSG}: High-Fidelity {3D} Shape Synthesis using Large-Scale Rectified Flow Models},
  journal      = {IEEE Transactions on Pattern Analysis and Machine Intelligence},
  year         = {2025},
  url          = {https://doi.org/10.1109/TPAMI.2025.3633512},
  pages        = {1--18},
  doi          = {10.1109/TPAMI.2025.3633512}
}

@inproceedings{liu2023rectifiedflow,
  author       = {Liu, Xingchao and Gong, Chengyue and Liu, Qiang},
  title        = {Flow Straight and Fast: Learning to Generate and Transfer Data with Rectified Flow},
  booktitle    = {International Conference on Learning Representations (ICLR)},
  year         = {2023},
  url          = {https://openreview.net/forum?id=XVjTT1nw5z}
}

@inproceedings{zhang2018lpips,
  author       = {Zhang, Richard and Isola, Phillip and Efros, Alexei A. and Shechtman, Eli and Wang, Oliver},
  title        = {The Unreasonable Effectiveness of Deep Features as a Perceptual Metric},
  booktitle    = {Proceedings of the IEEE Conference on Computer Vision and Pattern Recognition (CVPR)},
  year         = {2018},
  pages        = {586--595},
  url          = {https://openaccess.thecvf.com/content_cvpr_2018/html/Zhang_The_Unreasonable_Effectiveness_CVPR_2018_paper.html}
}

@inproceedings{fan2017psgn,
  author       = {Fan, Haoqiang and Su, Hao and Guibas, Leonidas J.},
  title        = {A Point Set Generation Network for {3D} Object Reconstruction From a Single Image},
  booktitle    = {Proceedings of the IEEE Conference on Computer Vision and Pattern Recognition (CVPR)},
  year         = {2017},
  pages        = {605--613},
  url          = {https://openaccess.thecvf.com/content_cvpr_2017/html/Fan_A_Point_Set_CVPR_2017_paper.html}
}

@inproceedings{tatarchenko2019reconstruction,
  author       = {Tatarchenko, Maxim and Richter, Stephan R. and Ranftl, Rene and Li, Zhuwen and Koltun, Vladlen and Brox, Thomas},
  title        = {What Do Single-View {3D} Reconstruction Networks Learn?},
  booktitle    = {Proceedings of the IEEE/CVF Conference on Computer Vision and Pattern Recognition (CVPR)},
  year         = {2019},
  pages        = {3405--3414},
  url          = {https://openaccess.thecvf.com/content_CVPR_2019/html/Tatarchenko_What_Do_Single-View_3D_Reconstruction_Networks_Learn_CVPR_2019_paper.html}
}

@inproceedings{huang2025compc,
  author       = {Huang, Tianxin and Yan, Zhiwen and Zhao, Yuyang and Lee, Gim Hee},
  title        = {{ComPC}: Completing a {3D} Point Cloud with {2D} Diffusion Priors},
  booktitle    = {International Conference on Learning Representations (ICLR)},
  year         = {2025},
  url          = {https://proceedings.iclr.cc/paper_files/paper/2025/hash/804f1fac094d7b751410b50066da3a63-Abstract-Conference.html},
  pages        = {51765--51784}
}

@inproceedings{li2025genpc,
  author    = {Li, An and Zhu, Zhe and Wei, Mingqiang},
  title     = {{GenPC}: Zero-shot Point Cloud Completion via {3D} Generative Priors},
  booktitle = {Proceedings of the IEEE/CVF Conference on Computer Vision and Pattern Recognition (CVPR)},
  pages     = {1308--1318},
  year      = {2025},
  doi       = {10.1109/CVPR52734.2025.00130}
}

@inproceedings{lu2025orientation,
  author       = {Lu, Yichong and Tian, Yuzhuo and Jiang, Zijin and Zhao, Yikun and Yang, Yuanbo and Ouyang, Hao and Hu, Haoji and Yu, Huimin and Shen, Yujun and Liao, Yiyi},
  title        = {Orientation Matters: Making {3D} Generative Models Orientation-Aligned},
  booktitle    = {Advances in Neural Information Processing Systems},
  year         = {2025},
  url          = {https://proceedings.neurips.cc/paper_files/paper/2025/hash/da75d2bbf862b86f10241d0887613b41-Abstract-Conference.html},
  volume       = {38},
  pages        = {148548--148583},
  doi          = {10.52202/085713-4968}
}

@inproceedings{meng2022sdedit,
  author    = {Meng, Chenlin and He, Yutong and Song, Yang and Song, Jiaming and Wu, Jiajun and Zhu, Jun-Yan and Ermon, Stefano},
  title     = {{SDEdit}: Guided Image Synthesis and Editing with Stochastic Differential Equations},
  booktitle = {International Conference on Learning Representations (ICLR)},
  year      = {2022},
  url       = {https://arxiv.org/abs/2108.01073}
}

@inproceedings{vggt,
  author       = {Wang, Jianyuan and Chen, Minghao and Karaev, Nikita and Vedaldi, Andrea and Rupprecht, Christian and Novotny, David},
  title        = {{VGGT}: Visual Geometry Grounded Transformer},
  booktitle    = {Proceedings of the IEEE/CVF Conference on Computer Vision and Pattern Recognition (CVPR)},
  year         = {2025},
  url          = {https://arxiv.org/abs/2503.11651},
  pages        = {5294--5306}
}

@inproceedings{depthanythingv3,
  author       = {Lin, Haotong and Chen, Sili and Liew, Jun Hao and Chen, Donny Y. and Li, Zhenyu and Zhao, Yang and Peng, Sida and Guo, Hengkai and Zhou, Xiaowei and Shi, Guang and Feng, Jiashi and Kang, Bingyi},
  title        = {{Depth Anything 3}: Recovering the Visual Space from Any Views},
  year         = {2026},
  url          = {https://proceedings.iclr.cc/paper_files/paper/2026/hash/e4cd50120b6d7e8daff1749d6bbaa889-Abstract-Conference.html},
  booktitle    = {International Conference on Learning Representations (ICLR)},
  pages        = {141261--141285}
}

@inproceedings{dai2017shape,
  author    = {Dai, Angela and Qi, Charles Ruizhongtai and Nie{\ss}ner, Matthias},
  title     = {Shape Completion Using {3D}-Encoder-Predictor {CNNs} and Shape Synthesis},
  booktitle = {Proceedings of the IEEE Conference on Computer Vision and Pattern Recognition (CVPR)},
  pages     = {5868--5877},
  year      = {2017}
}

@inproceedings{han2017highres,
  author    = {Han, Xiaoguang and Li, Zhen and Huang, Haibin and Kalogerakis, Evangelos and Yu, Yizhou},
  title     = {High-Resolution Shape Completion Using Deep Neural Networks for Global Structure and Local Geometry Inference},
  booktitle = {Proceedings of the IEEE International Conference on Computer Vision (ICCV)},
  pages     = {85--93},
  year      = {2017}
}

@inproceedings{cai2024odgnet,
  author       = {Cai, Pingping and Scott, Deja and Li, Xiaoguang and Wang, Song},
  title        = {Orthogonal Dictionary Guided Shape Completion Network for Point Cloud},
  booktitle    = {Proceedings of the AAAI Conference on Artificial Intelligence},
  pages        = {864--872},
  year         = {2024},
  volume       = {38},
  number       = {2},
  doi          = {10.1609/aaai.v38i2.27845},
  url          = {https://ojs.aaai.org/index.php/AAAI/article/view/27845}
}

@inproceedings{yan2025symmcompletion,
  author       = {Yan, Hongyu and Li, Zijun and Luo, Kunming and Lu, Li and Tan, Ping},
  title        = {{SymmCompletion}: High-Fidelity and High-Consistency Point Cloud Completion with Symmetry Guidance},
  booktitle    = {Proceedings of the AAAI Conference on Artificial Intelligence},
  pages        = {9094--9102},
  year         = {2025},
  volume       = {39},
  number       = {9},
  doi          = {10.1609/aaai.v39i9.32984},
  url          = {https://ojs.aaai.org/index.php/AAAI/article/view/32984}
}

@inproceedings{chen2025paco,
  author    = {Chen, Zhaiyu and Wang, Yuqing and Nan, Liangliang and Zhu, Xiao Xiang},
  title     = {Parametric Point Cloud Completion for Polygonal Surface Reconstruction},
  booktitle = {Proceedings of the IEEE/CVF Conference on Computer Vision and Pattern Recognition (CVPR)},
  pages     = {11749--11758},
  year      = {2025}
}

@inproceedings{chen2026unico,
  author       = {Chen, Zhaiyu and Wang, Yuqing and Zhu, Xiao Xiang},
  title        = {Unified Primitive Proxies for Structured Shape Completion},
  year         = {2026},
  url          = {https://openaccess.thecvf.com/content/CVPR2026/html/Chen_Unified_Primitive_Proxies_for_Structured_Shape_Completion_CVPR_2026_paper.html},
  booktitle    = {Proceedings of the IEEE/CVF Conference on Computer Vision and Pattern Recognition (CVPR)},
  pages        = {7457--7467}
}

@inproceedings{zhang2026utonia,
  author    = {Zhang, Yujia and Wu, Xiaoyang and Yang, Yunhan and Fan, Xianzhe and Li, Han and Zhang, Yuechen and Huang, Zehao and Wang, Naiyan and Zhao, Hengshuang},
  title     = {{Utonia}: Toward One Encoder for All Point Clouds},
  booktitle = {Proceedings of the International Conference on Machine Learning (ICML)},
  volume    = {306},
  pages     = {159370--159384},
  year      = {2026},
  url       = {https://proceedings.mlr.press/v306/zhang26gs.html}
}

@inproceedings{lugmayr2022repaint,
  author    = {Lugmayr, Andreas and Danelljan, Martin and Romero, Andres and Yu, Fisher and Timofte, Radu and Van Gool, Luc},
  title     = {{RePaint}: Inpainting Using Denoising Diffusion Probabilistic Models},
  booktitle = {Proceedings of the IEEE/CVF Conference on Computer Vision and Pattern Recognition (CVPR)},
  pages     = {11461--11471},
  year      = {2022}
}

@inproceedings{chung2023diffusion,
  author    = {Chung, Hyungjin and Kim, Jeongsol and McCann, Michael Thompson and Klasky, Marc Louis and Ye, Jong Chul},
  title     = {Diffusion Posterior Sampling for General Noisy Inverse Problems},
  booktitle = {International Conference on Learning Representations (ICLR)},
  year      = {2023},
  url       = {https://openreview.net/forum?id=OnD9zGAGT0k}
}

@inproceedings{sen2023scarp,
  author    = {Sen, Bipasha and Agarwal, Aditya and Singh, Gaurav and Bhowmick, Brojeshwar and Sridhar, Srinath and Krishna, Madhava},
  title     = {{SCARP}: {3D} Shape Completion in {ARbitrary} Poses for Improved Grasping},
  booktitle = {IEEE International Conference on Robotics and Automation (ICRA)},
  pages     = {3838--3845},
  year      = {2023},
  doi       = {10.1109/ICRA48891.2023.10160365}
}

@inproceedings{humt2026evaluating,
  author    = {Humt, Matthias and Hillenbrand, Ulrich and Triebel, Rudolph},
  title     = {Evaluating Latent Generative Paradigms for High-Fidelity {3D} Shape Completion from a Single Depth Image},
  booktitle = {International Conference on 3D Vision (3DV)},
  year      = {2026},
  pages        = {1511--1521},
  doi          = {10.1109/3DV69130.2026.00144},
  url          = {https://ieeexplore.ieee.org/document/11533253}
}

@inproceedings{collins2022abo,
  author    = {Collins, Jasmine and Goel, Shubham and Deng, Kenan and Luthra, Achleshwar and Xu, Leon and Gundogdu, Erhan and Zhang, Xi and Yago Vicente, Tomas F. and Dideriksen, Thomas and Arora, Himanshu and Guillaumin, Matthieu and Malik, Jitendra},
  title     = {{ABO}: Dataset and Benchmarks for Real-World {3D} Object Understanding},
  booktitle = {Proceedings of the IEEE/CVF Conference on Computer Vision and Pattern Recognition (CVPR)},
  year      = {2022},
  pages     = {21126--21136},
  url       = {https://openaccess.thecvf.com/content/CVPR2022/html/Collins_ABO_Dataset_and_Benchmarks_for_Real-World_3D_Object_Understanding_CVPR_2022_paper.html}
}

@inproceedings{khanna2024hssd,
  author    = {Khanna, Mukul and Mao, Yongsen and Jiang, Hanxiao and Haresh, Sanjay and Shacklett, Brennan and Batra, Dhruv and Clegg, Alexander and Undersander, Eric and Chang, Angel X. and Savva, Manolis},
  title     = {Habitat Synthetic Scenes Dataset ({HSSD-200}): An Analysis of {3D} Scene Scale and Realism Tradeoffs for {ObjectGoal} Navigation},
  booktitle = {Proceedings of the IEEE/CVF Conference on Computer Vision and Pattern Recognition (CVPR)},
  year      = {2024},
  pages     = {16384--16393},
  url       = {https://openaccess.thecvf.com/content/CVPR2024/html/Khanna_Habitat_Synthetic_Scenes_Dataset_HSSD-200_An_Analysis_of_3D_Scene_CVPR_2024_paper.html}
}

@article{fu2021future,
  author  = {Fu, Huan and Jia, Rongfei and Gao, Lin and Gong, Mingming and Zhao, Binqiang and Maybank, Steve and Tao, Dacheng},
  title   = {{3D-FUTURE}: {3D} Furniture Shape with {TextURE}},
  journal = {International Journal of Computer Vision},
  volume  = {129},
  number  = {12},
  pages   = {3313--3337},
  year    = {2021},
  doi     = {10.1007/s11263-021-01534-z},
  url     = {https://doi.org/10.1007/s11263-021-01534-z}
}

@article{besl1992registration,
  author = {Paul J. Besl and Neil D. McKay},
  title = {A method for registration of {3-D} shapes},
  journal = {IEEE Transactions on Pattern Analysis and Machine Intelligence},
  volume = {14},
  number = {2},
  pages = {239--256},
  year = {1992},
  doi = {10.1109/34.121791}
}
}

\end{document}